\documentclass{article}

\usepackage{iclr2027_conference,times}
\usepackage{hyperref}

\usepackage{amsmath,amsfonts,bm}

\def\eqref#1{(\ref{#1})}

\def\1{\bm{1}}

\DeclareMathAlphabet{\mathsfit}{\encodingdefault}{\sfdefault}{m}{sl}
\SetMathAlphabet{\mathsfit}{bold}{\encodingdefault}{\sfdefault}{bx}{n}

\usepackage{url}
\usepackage[table]{xcolor}
\usepackage[colorinlistoftodos]{todonotes}
\colorlet{TTzJcolor}{blue}
\colorlet{tiEqcolor}{teal}
\colorlet{gAmdcolor}{violet}

\usepackage{booktabs}
\usepackage{siunitx}
\usepackage{graphicx}
\usepackage{array}
\usepackage{multirow}
\usepackage{subcaption}
\usepackage{placeins}
\usepackage{float}
\usepackage{amsthm}
\usepackage[ruled,vlined,noend]{algorithm2e}
\SetAlgoCaptionSeparator{:}
\SetAlCapFnt{\normalfont}
\SetAlCapNameFnt{\bfseries}
\SetInd{0.45em}{0.8em}
\newtheorem{lemma}{Lemma}

\title{DepthQuant: Depth Error Propagation for Mixed-Precision Bit Allocation}

\iclrfinalcopy
\author{Zikang Zhu, Weikang Meng, Zheng Zhang\thanks{Corresponding author.}\\
  SMULL Lab, Harbin Institute of Technology, Shenzhen, China\\
  \texttt{zikangzhu02@gmail.com}\\
  \texttt{zacharymengwk@gmail.com}\\
  \texttt{darrenzz219@gmail.com}}

\begin{document}

\maketitle

\begin{abstract}
Mixed-precision quantization assigns a bit width to each unit of a large
language model under a fixed bit budget, but most current methods decide the
allocation from single-layer information and fall well short of full precision.
This may be partly because single-layer methods miss information from deeper
layers: similar quantization errors can produce different responses at the model
output. To address this, we propose DepthQuant{
\renewcommand{\thefootnote}{\textdagger}%
\footnote{Code: \url{https://github.com/ZikangZhu-02/DepthQuant}}}, a mixed-precision quantization
method that uses depth error propagation as the signal that drives the bit
allocation. By measuring the response each precision change induces one layer
deeper and how much it changes the model output, DepthQuant spends the bit budget
where more precision reduces that measured change the most. Built on this principle, DepthQuant introduces a
cohesive multi-scale design: short-depth response scoring ranks precision changes
by the response they induce one layer deeper, full-depth allocation then adjusts
the resulting allocation by the error's effect on the model output, and a final
step sets each row's range from information in its own layer. Experiments show that DepthQuant improves on the compared baselines in most
evaluated settings, reducing perplexity by up to 40.6\% at 2.5-bit average precision relative to the best-performing baseline. At 2-bit average precision, DepthQuant also achieves substantial gains over the mixed-precision baseline across all eight models, improving six-task zero-shot accuracy by up to 11.6 percentage points.
\end{abstract}

\section{Introduction}
\label{sec:intro}

Large language models (LLMs) now handle a wide range of natural language tasks
\citep{touvron2023llama2,dubey2024llama3,yang2025qwen3}, from dialogue to code
generation, and their capabilities improve with scale. Scaling, however, drives
up memory and inference costs, which are increasingly hard to sustain. Model
compression has therefore become a standard tool for reducing these costs while
retaining as much accuracy as possible, and weight-only quantization is among the
most widely adopted choices \citep{frantar2022gptq,lin2023awq}.

Quantization methods differ mainly in when they reduce precision and how finely
they do so. Post-training quantization (PTQ) stores the weights of a trained
model at low precision, using a small calibration set instead of retraining; a
uniform bit width is the simplest such choice, and in practice it is often
accurate enough \citep{frantar2022gptq,lin2023awq}. As the budget shrinks,
however, one bit does not cost the same everywhere: a uniform choice either
spends bits on weights that are robust to quantization, or quantizes sensitive
ones as coarsely as the rest. As a more principled solution, mixed-precision
quantization (MPQ) instead assigns a bit width per unit, under a constraint on
the average precision. Depending on the method, the unit is a layer
\citep{dong2020hawq,ma2023ompq,lee2025amq}, a group of columns
\citep{huang2024slimllm}, or an output channel
\citep{zheng2026mixllm,chenadapting}. Most MPQ methods follow the same two
steps: score how much each unit is harmed by quantization, then allocate bits
under the budget.

However, in most of these methods the score is computed where the error is
introduced. SliM-LLM \citep{huang2024slimllm} ranks quantization groups within
each layer by an activation-aware salience score, and reuses that score to weight
the quantizer calibration. CMPQ \citep{chenadapting} sets each output channel's
precision from activation statistics, so its criterion stays confined to the
channel. SignRoundV2 \citep{cheng2025signroundv2} selects layer-wise widths by dynamic programming over a layer-local criterion that weighs the quantization-induced reconstruction error by the task-loss gradient at that layer. Our score observes that error at an explicit intermediate point.

\begin{figure*}[!t]
\vspace{-2ex}
\centering
\begin{subfigure}{0.325\textwidth}
\includegraphics[width=\linewidth]{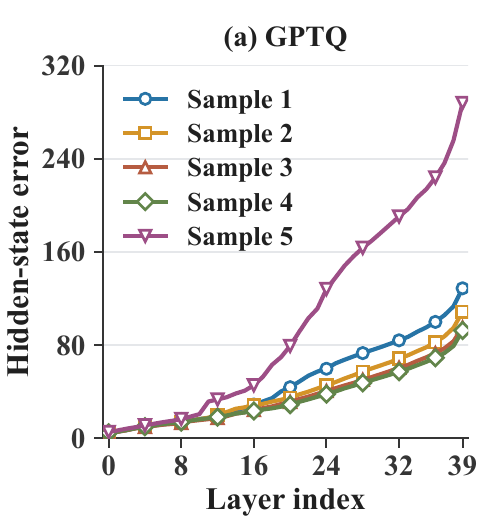}
\phantomcaption\label{fig:motivation:a}
\end{subfigure}\hfill
\begin{subfigure}{0.325\textwidth}
\includegraphics[width=\linewidth]{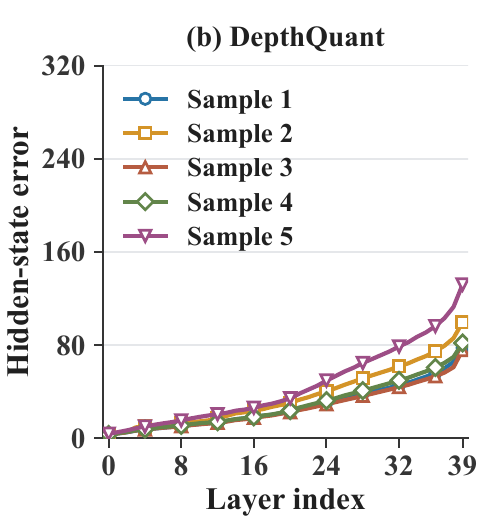}
\phantomcaption\label{fig:motivation:b}
\end{subfigure}\hfill
\begin{subfigure}{0.325\textwidth}
\includegraphics[width=\linewidth]{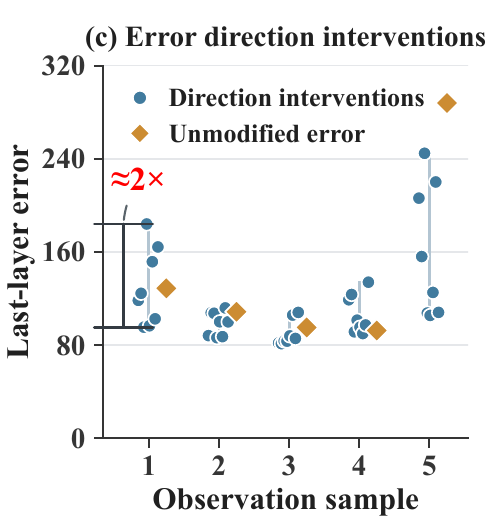}
\phantomcaption\label{fig:motivation:c}
\end{subfigure}
\vspace{-4ex}
\caption{Propagation and directional sensitivity of a quantization error. Only
the first layer of Llama-2-13B is quantized, at a requested average of 3~bit.
(a)~GPTQ and (b)~DepthQuant share one backend and the same five calibration
samples; the vertical axis is the Frobenius norm of the hidden-state error
against the full-precision model. (c)~flips the channel signs of the initial
error at approximately fixed norm and reports the last-layer error before the
final normalization.}
\vspace{-3ex}
\label{fig:motivation}
\end{figure*}

However, the assumption behind these criteria shows its limits at the model
output: errors of similar magnitude within a layer do not necessarily have
similar effects. To visualize this, we quantize only the first layer of
Llama-2-13B at a requested average of 3~bit with the GPTQ backend, keep every
later layer in full precision, and track the hidden-state error at each layer as
the Frobenius norm of its deviation from the full-precision model, for the same
five calibration samples. As shown in Figure~\ref{fig:motivation:a}, the five
samples exhibit comparable errors immediately after quantization, yet these
errors diverge substantially as they propagate through the network, with their
relative ordering also changing across depth. This shows that local
reconstruction error can be a poor proxy for the error after propagation. To
further isolate the source of this discrepancy, we flip the channel-wise signs
of the initial quantization error while keeping its Frobenius norm nearly
unchanged, and we repeat the measurement for eight such interventions per
sample; as shown in Figure~\ref{fig:motivation:c}, this changes the last-layer
error before the final normalization by nearly $2\times$, demonstrating that
errors with similar magnitudes within a layer can produce significantly
different propagated effects. These observations expose a limitation of
conventional layer-wise objectives: they evaluate quantization error where it is
introduced, before it interacts with the following network, and therefore fail to
capture how seemingly similar local errors can lead to very different errors at the model output.

Motivated by these observations, we propose DepthQuant, which allocates precision
according to how quantization errors propagate through network depth rather than
how large they are where they are introduced. DepthQuant first performs
Short-Depth Response Scoring: for each candidate precision change, we inject its induced
perturbation at the corresponding module output and measure the response
after propagation through the immediately following network. This captures how
the network transforms the quantization error while avoiding the prohibitive cost
of propagating every candidate through the entire model. The resulting scores
define one allocation path per layer. Under the same GPTQ backend, this path
lowers the later-layer errors of the same five samples and narrows their spread
(Figure~\ref{fig:motivation:b}). Furthermore, DepthQuant performs Full-Depth Allocation:
it evaluates the resulting budget states by their effect on the final output
distribution and reallocates bits across layers under exactly the same total
parameter-bit budget. Finally, with the allocation fixed, we refine each output
row’s quantization range using local reconstruction. Together, Short-Depth Response
Scoring and Full-Depth Allocation progressively extend the observation depth from
the immediate propagated response to the final model output, allowing the bit
allocation to reflect how quantization errors actually evolve through the
network.

We evaluate on eight models at three requested average precisions that
include a 2-bit case. At a requested average of 2.5 bit it lowers perplexity by up to 40.6\% over the strongest baseline, and in the 2-bit case it improves
downstream tasks by up to 11.6 percentage points over SliM. It
comes out ahead of uniform quantization, of recent within-layer allocation
methods \citep{huang2024slimllm,cheng2025signroundv2}, and of a method that
searches bit-width configurations from the final output \citep{lee2025amq}. Ablations confirm that each of the three stages contributes to the overall gains. DepthQuant outperforms most of the evaluated baselines across different precision settings, with particularly substantial gains at 2-bit average precision.
The details are reported in Section~\ref{sec:experiments}.

\begin{figure*}[!t]
\vspace{-1ex}
\centering
\includegraphics[width=0.91\linewidth]{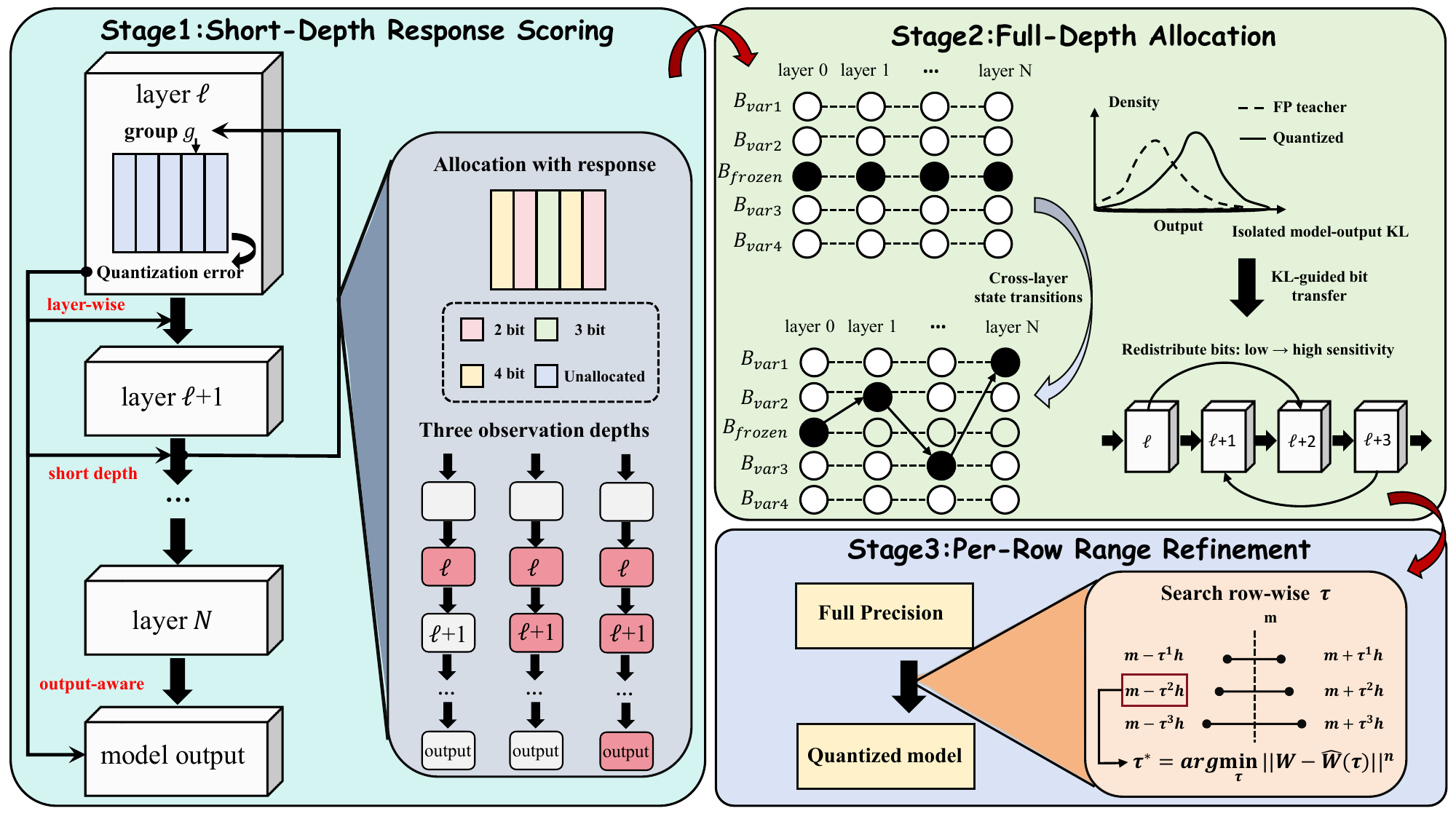}
\caption{DepthQuant in three stages. (1)~\textbf{Short-Depth Response Scoring} ranks
candidate precision changes by the response they induce one layer deeper and
freezes one allocation path per layer; (2)~\textbf{Full-Depth Allocation} prices
those paths' reachable budget states at the model output and moves bits between
layers under the same parameter-bit budget; (3)~\textbf{per-row range refinement}
sets each assigned output row's range from its own weights.}
\label{fig:mainfig}
\vspace{-1ex}
\end{figure*}

\section{Related Work}
\paragraph{Weight-only quantization.}
Weight-only post-training quantization stores pretrained weights in low precision, keeps activations in floating point, and needs no retraining. GPTQ~\citep{frantar2022gptq} quantizes weight columns sequentially and uses approximate inverse-Hessian information to update the remaining unquantized weights, compensating for the resulting layer-output error. AWQ~\citep{lin2023awq} rescales channels to protect activation-salient weights from rounding; HQQ~\citep{badri2023hqq} instead optimizes the weight-reconstruction error without calibration data, and a further line learns the rounding rule or clipping thresholds rather than computing them
\citep{nagel2020adaround,shao2023omniquant}. These methods allocate precision uniformly and ignore how tolerance to quantization differs across weights. Their reconstruction procedures improve the quantizer at a given bit width, rather than determine where additional precision is most useful.

\paragraph{Mixed-precision quantization.}
Mixed-precision quantization assigns a bit width to each unit. A common approach scores each unit from its own weights or activations:
CMPQ~\citep{chenadapting} uses activation statistics,
SliM-LLM~\citep{huang2024slimllm} combines salience-guided group allocation, local output matching, and salience-aware calibration,
APTQ~\citep{guan2024aptq} uses attention-output-aware second-order sensitivity,
and SignRoundV2~\citep{cheng2025signroundv2} scores each layer by the
gradient weighted by its quantization deviation. Others score units from the loss: HAWQ-V2~\citep{dong2020hawq} averages Hessian traces of it
and MixLLM~\citep{zheng2026mixllm} measures output-channel salience with respect to it.CLADO~\citep{deng2025mixed} estimates pairwise cross-layer quantization costs through forward evaluations on calibration data and incorporates them into an integer quadratic program for joint bit assignment. GAMMA~\citep{yao2026gamma} learns bit-selection preferences under a global budget. The sensitivity criterion determines which units receive more precision under the available budget.

\paragraph{Beyond within-layer signals.}
Prior work incorporates information beyond local reconstruction in several ways. MixQuant~\citep{misra2026mixquant} evaluates distortion under quantized upstream contexts.
MixLLM~\citep{zheng2026mixllm}, SqueezeLLM~\citep{kim2024squeezellm}, and GuidedQuant~\citep{kim2025guidedquant} use loss-derived sensitivity to guide precision allocation or quantizer optimization. AMQ~\citep{lee2025amq}, AutoMixQ~\citep{huang2025automixq}, and MixFrag~\citep{opi2026mixfrag} guide allocation through predicted model quality, global losses, or output-distribution changes, respectively. DepthQuant couples short-depth response scoring with full-depth output calibration, capturing error amplification beyond the perturbed module with short backward passes while retaining global guidance for cross-layer allocation.

\paragraph{Efficient Transformer inference.}
Longer sequences raise attention costs, while larger models require more
memory and bandwidth for weights. Sparse and linear attention reduce
computation, whereas pruning and quantization compress weights.
DeepSeek's Native Sparse Attention~\citep{yuan2025nsa} combines block
summaries, selected blocks, and a sliding window to score fewer keys per query. Linear attention avoids quadratic cost by reusing a key--value summary
across queries~\citep{katharopoulos2020transformers}. In vision Transformers, PolaFormer and PolaFormer++~\citep{polaformer,polaformer++}
preserve query--key polarity, while NaLaFormer~\citep{nalaformer} restores
the role of query norms. In LLMs, STILL~\citep{meng2026still} combines
sparse softmax attention on salient tokens with linear attention on the rest.
With sparse storage, pruning leaves fewer weights to read from memory.
Wanda~\citep{sun2024wanda} ranks weights by activation-scaled magnitude,
whereas TOM-Pruning~\citep{hao2026tompruning} considers the direction of
output perturbations. Quantization instead uses fewer bits per weight.
We focus on mixed-precision bit allocation.
\section{Method}
\label{sec:method}

Mixed-precision post-training quantization must decide, under a fixed
parameter-bit budget, how many bits each unit receives. Different units
tolerate quantization very differently, so a uniform precision cannot spend
the budget where it is most needed; the allocation must be driven by a faithful
measurement of each unit's response to quantization. In this section, we propose
\textbf{DepthQuant}, which decides the allocation from how quantization errors propagate
through depth. Section~\ref{sec:prelim} fixes the quantization and budget
language used throughout. Section~\ref{sec:c1} presents Short-Depth Response Scoring
(Stage 1), which ranks precision changes by the response they induce one layer
deeper; Section~\ref{sec:c2} presents Full-Depth Allocation (Stage 2), which
extends the observation to the model output by pricing a few budget states per
layer; Section~\ref{sec:frac} presents the per-row range refinement (Stage 3),
which adapts the quantization range of each output row once the allocation is
fixed; and Section~\ref{sec:procedure} gives the complete procedure. Figure~\ref{fig:mainfig} summarizes the three stages.

\subsection{Preliminaries: quantization and mixed-precision budgets}
\label{sec:prelim}

Consider a pretrained large language model as a stack of $L$ transformer
layers indexed by $\mathcal{L}=\{0,\ldots,L-1\}$. Our scope is weight-only
post-training quantization: the weights of the linear modules inside them are
quantized after training, while embeddings, normalization parameters, and the
output head remain in full precision. We use the layer as the basic measure of
how far a quantization error propagates.

We first recall the affine uniform quantizer used at a fixed precision. A
real weight $w$ is mapped to one of $2^{b}$ integer codes by a scale $s>0$
and an integer zero-point $z$,
\begin{equation}
    q=\operatorname{clip}\!\bigl(\lfloor w/s\rceil + z,\;0,\;2^{b}-1\bigr),
    \qquad
    \hat w=s\,(q-z),
    \label{eq:affine_quant}
\end{equation}
where $\lfloor\cdot\rceil$ denotes rounding and $\operatorname{clip}$
bounds the code to the representable integer range. For a set of values with
element range $[w_{\min},w_{\max}]$, the standard asymmetric min--max
choices of the scale and zero point are
\begin{equation}
    s=\frac{w_{\max}-w_{\min}}{2^{b}-1},
    \qquad
    z=-\Big\lfloor \frac{w_{\min}}{s}\Big\rceil,
    \label{eq:minmax_scale_zero}
\end{equation}
so that the interval endpoints determine the reconstruction grid up to the
integer rounding of $z$ (at $b=1$ the grid has two levels, one of which is zero).

Mixed precision decides how many bits each unit receives. The allocation
operates on the linear modules of each transformer block, i.e., the
attention projections and the feed-forward matrices (for example the
$q$/$k$/$v$/$o$ projections and the $up$/$gate$/$down$ matrices). For a
target module $a$ of layer $\ell$, we split its input columns into
contiguous column blocks $\mathcal{I}_{\ell,a,j}$ of at most the declared
group size. A \textit{precision unit} $g=(a,j)$ is one such column block
together with all of its output rows; every weight in the unit shares one
bit width. Writing $W_{\ell,a}\in\mathbb{R}^{m\times n}$ for the module
weight, the unit's weights and its parameter count are
\begin{equation}
    W_{\ell,g}=W_{\ell,a}[:,\mathcal{I}_{\ell,a,j}],
    \qquad
    P_{\ell,g}=m\,|\mathcal{I}_{\ell,a,j}|,
    \label{eq:precision_unit}
\end{equation}
so $P_{\ell,g}$ counts the number of target weights that the assigned
precision applies to, and the column block is the allocation granularity. A
mixed-precision map $\mathfrak m$ assigns to every unit a bit width
$b_{\ell,g}\in\mathcal{B}$, where $\mathcal{B}$ is the declared admissible
set of integer bit widths for the setting, and has
target-weight parameter-bit count
\begin{equation}
    \mathsf B(\mathfrak m)=\sum_{\ell,g}P_{\ell,g}\,b_{\ell,g}.
    \label{eq:global_budget}
\end{equation}
For a requested average precision $\bar b_{\mathrm{req}}$ over the declared
decoder-block linear weights, the nominal parameter-bit budget is
$B_{\mathrm{req}}=\bar b_{\mathrm{req}}\sum_{\ell,g}P_{\ell,g}$.

\subsection{Short-Depth Response Scoring}
\label{sec:c1}

A candidate's local reconstruction error is measured where the error is
introduced, so it ignores how the following network interacts with that error.
Short-Depth Response Scoring instead scores every candidate by the propagated
response of its perturbation, observed at the next layer, and freezes the
resulting ranking into one allocation path per layer.

\paragraph{Measuring candidates by their propagated response.}
A candidate is the concrete intervention of quantizing unit $g$ to $b$ bits.
Over $N$ fixed calibration inputs, with
$X_{\ell,g}^{(n)}$ the input activations restricted to precision unit
$(\ell,g)$, the candidate perturbation is
\begin{equation}
    u_{\ell,g,b}^{(n)}
    =X_{\ell,g}^{(n)}
      \bigl(Q_b^{\mathrm{probe}}(W_{\ell,g})-W_{\ell,g}\bigr)^{\top},
    \label{eq:local_perturbation}
\end{equation}
where $Q_b^{\mathrm{probe}}$ is the $b$-bit quantizer that instantiates the
intervention. All tensors are vectorized when
used in Jacobians or norms. The perturbation is inserted at the module output
and replayed through the actual intervening path of the network.

We score each candidate by propagating its perturbation to a fixed
observation point $e$; the network segment between the module output where
the perturbation enters the computation and $e$ is the measurement horizon.
The horizon is fixed: it covers the remainder of the source layer and then the
next layer, which directly receives the perturbation and interacts with it, so the
measurement spans one complete Transformer unit and the observation point $e$ is
the output of that layer; Appendix~\ref{app:ablations} defines the horizon depth
and reports its diagnostic. For the last
layer, where no next layer exists, the horizon is shortened and continued through the
final normalization and language-model head, so that its endpoint is the model
output. The propagated response is measured in first order: for each
calibration input we run the horizon once in full precision, keep the
resulting activations as the linearization point, and let
$J_{\ell,g\rightarrow e}^{(n)}$ denote the Jacobian of the horizon-endpoint
output with respect to the perturbed module's output at this point. The
propagated perturbation of the candidate is
\begin{equation}
    v_{\ell,g,b}^{(n)}
    =J_{\ell,g\rightarrow e}^{(n)}\,u_{\ell,g,b}^{(n)},
    \label{eq:propagated_perturbation}
\end{equation}

The response cost of candidate $(\ell,g,b)$ is the mean squared norm of its
propagated response,
\begin{equation}
    C_{\ell,g}(b)
    =\frac{1}{N}\sum_{n=1}^{N}
      \bigl\|v_{\ell,g,b}^{(n)}\bigr\|_2^2,
    \label{eq:propagated_response}
\end{equation}
which is the quantity this stage ranks. Computing each
$C_{\ell,g}(b)$ exactly requires propagating each candidate separately, which
is prohibitive at the scale of all candidate precision changes. Instead we
draw $K$
independent random $\pm1$ probe vectors $\xi_{n,k}$ and estimate
\begin{equation}
    \widehat C_{\ell,g}(b)
    =\frac{1}{NK}\sum_{n=1}^{N}\sum_{k=1}^{K}
      \bigl(\xi_{n,k}^{\top}v_{\ell,g,b}^{(n)}\bigr)^2,
    \label{eq:vjp_estimator}
\end{equation}
a standard Hutchinson-type randomized quadratic-form estimator
\citep{hutchinson1990stochastic} evaluated
without materializing any Jacobian: the scalar $\xi^{\top}Ju$ is computed as
one vector--Jacobian product (VJP) $(\xi^{\top}J)u$. The estimate is unbiased for
the linearized response energy at the stated linearization points, as the
following lemma states; its proof appears in Appendix~\ref{app:proofs}.

\begin{lemma}[Unbiased propagated-response estimator]
\leavevmode\phantomsection\label{lem:vjp_unbiased}
For fixed model weights, calibration examples, candidate perturbations, and
linearization points, if the $\xi_{n,k}$ are independent Rademacher vectors,
then
\begin{equation}
    \mathbb{E}_{\xi}\!\left[\widehat C_{\ell,g}(b)\right]
    =C_{\ell,g}(b).
    \label{eq:vjp_unbiased}
\end{equation}
\end{lemma}

The guarantee is per candidate at the linearization points fixed above, and the
probe count is part of the measured setting (Table~\ref{tab:probe_count}). On
sampled candidates the ranking induced by the score agrees with the measured
response, and the score tracks the model-output divergence of those candidates
more closely than the local reconstruction error does
(Appendix~\ref{app:ablations}).

\paragraph{Constructing the allocation path.}
For each layer we build the path from its lowest admissible map, repeatedly
applying the one-step precision change with the largest estimated reduction
in response cost per added parameter bit. A unit can therefore appear more
than once, for example in $2\!\rightarrow\!3$ and then $3\!\rightarrow\!4$
changes. Every path state is a concrete mixed-precision map with an exact
integer parameter-bit count. The greedy construction yields an allocation path
$\pi_\ell$: each later state contains all changes of earlier states, and the
allocation order is fixed once and does not depend on the target budget. Once
the path is fixed, the Stage-1 state is the reachable state whose integer
count is nearest the requested per-layer budget; we write its map and count as
$\mathfrak m^{\mathrm{st}}_\ell$ and $q^{\mathrm{st}}_\ell$, and the
parameter-bit count of the Stage-1 map as
$B_1=\sum_\ell q^{\mathrm{st}}_\ell$.

\subsection{Full-Depth Allocation}
\label{sec:c2}

Short-Depth Response Scoring measures each precision change at the layer that directly
receives the error it creates, so it captures how strongly that error propagates
once it has interacted with the following network. It remains a measurement over
a fixed horizon, however, and does not observe how a layer's overall assignment
affects the model output. Full-Depth Allocation completes the picture by
extending the observation to the model output: it prices, for each layer, the
budget states admitted by the cap of Eq.~\eqref{eq:cap} against the full-precision
model, and then moves bits between
layers while keeping the parameter-bit count of the map unchanged.

For layer $\ell$, we index the admissible states of its frozen allocation path
$\pi_\ell$ by $s$: the state is admitted when its requested per-layer average
precision $\widetilde b_{\ell,s}$ lies within the cap $c$ of the target
$\bar b_{\mathrm{req}}$,
\begin{equation}
    |\widetilde b_{\ell,s}-\bar b_{\mathrm{req}}|\le c,
    \label{eq:cap}
\end{equation}
that is, within the amount by which the average precision requested of a layer
may depart from the target, together with the Stage-1 state. Every such state
fixes one concrete mixed-precision map $\mathfrak m_{\ell,s}$ and its exact
integer parameter-bit count $q_{\ell,s}$.

Every budget state is priced on its own: we quantize only layer $\ell$
according to that state, keep the others in full precision, and measure
how far the output distribution moves from the full-precision one.
With $z_{\mathrm{FP},t}(x)$ and $z_{\ell,s,t}^{\mathrm{iso}}(x)$ denoting the
reference and state logits at a valid next-token position $t$, the response
cost $k_{\ell,s}$ is the empirical KL divergence between the two softmax
distributions,
\begin{equation}
    k_{\ell,s}
    =\frac{1}{|\mathcal T_{\mathrm{KL}}|}
      \sum_{(x,t)\in\mathcal T_{\mathrm{KL}}}
      \mathrm{KL}\!\left(
       \mathrm{softmax}(z_{\mathrm{FP},t}(x))
       \,\middle\|\,
       \mathrm{softmax}(z_{\ell,s,t}^{\mathrm{iso}}(x))
      \right),
    \label{eq:isolated_kl}
\end{equation}
evaluated on calibration slices $\mathcal T_{\mathrm{KL}}$ that are disjoint
from the scoring set of the first stage, and the allocation compares states by
their sum over the frozen path domain. On preselected layer pairs the joint divergence follows this sum to within $0.34\%$
(one adjacent middle pair, $3.27\%$; Appendix~\ref{app:ablations}).

A layer stays at its Stage-1 state when
the cap window admits no other state on its path; let
$\mathcal{L}_{\mathrm{frz}}$ be those layers and $B_{\mathrm{frozen}}$ the
count their Stage-1 states contribute. The remaining part
$B_{\mathrm{var}}=B_1-B_{\mathrm{frozen}}$ must be covered by the states
selected for the other layers. We choose one state $s_\ell$ per layer in
$\mathcal{L}\setminus\mathcal{L}_{\mathrm{frz}}$ to minimize the total cost,
\begin{equation}
    \min_{\{s_\ell\}}\;\sum_{\ell\notin\mathcal{L}_{\mathrm{frz}}} k_{\ell,s_\ell}
    \quad\text{subject to}\quad
    \sum_{\ell\notin\mathcal{L}_{\mathrm{frz}}} q_{\ell,s_\ell}=B_{\mathrm{var}},
    \label{eq:layer_dp}
\end{equation}
a multiple-choice problem solved exactly for the costs of
Eq.~\eqref{eq:isolated_kl} by dynamic programming over the states that the frozen
Stage-1 paths make reachable. The Stage-1
state is admissible for every non-frozen layer and every $q_{\ell,s}$ is an
integer, so a solution always exists and never changes the total count. The
reported results in Section~\ref{sec:experiments} are measured on the jointly
quantized models.


\subsection{Per-row range refinement}
\label{sec:frac}

With the allocation fixed, the per-row range refinement searches the
quantization parameters of each assigned output row against local
reconstruction, without changing the bit map. For an output row $r$ with
weight range $[w_{\min},w_{\max}]$, midpoint $m_r$ and half-range $h$, the
candidate range is
\begin{equation}
    [\,m_r-\tau h,\;m_r+\tau h\,], \qquad \tau\in\mathcal{T},
    \label{eq:range_factor}
\end{equation}
where $\mathcal{T}$ is the fixed grid $\{0.50,0.525,\dots,1.10\}$; the factor
$\tau$ scales how much of the row's weight range the grid covers. Each
candidate range determines the row's affine grid through the same rule as
Eq.~\eqref{eq:minmax_scale_zero}, so its resolution and the clipping of its
extreme weights follow from $\tau$; for each row we take the factor that
minimizes its own weight-reconstruction error, searched inside the quantization
pass (Appendix~\ref{app:implementation}). For low-bit rows with extremely sparse codebooks, this concentrates codes around the dominant weight mass rather than extreme values.
Which classes are searched follows
the reported configuration: W2/W3/W4 at 2.5/3.0 with candidate bits $\{2,3,4\}$,
and W1/W2 at 2~bit with $\{1,2,3\}$, where W3 keeps the plain asymmetric fit it
receives during quantization.

\subsection{Full procedure}
\label{sec:procedure}

Algorithm~\ref{alg:method} in Appendix~\ref{app:algorithm} summarizes the
complete procedure: Stage~1 scores each candidate by its response and freezes
one allocation path per layer, Stage~2 prices the reachable budget states at the
model output under the frozen parameter-bit count, and Stage~3 sets the range of
each assigned output row. The Stage-2 pricing and the deployment share the GPTQ
backend family, while the perturbation
$u_{\ell,g,b}$ of each candidate is produced with an asymmetric min--max RTN
quantizer. At 2~bit Stage 3 covers W1/W2 and at 2.5/3.0 the active W2/W3/W4
classes, each output row choosing its factor on the fixed $\tau$ grid by local
weight-reconstruction error. Appendix~\ref{rev:ttzj_activation} discusses weight--activation quantization.

\begin{table}[!t]
\centering
\caption{\textbf{Low-bit per-task zero-shot results for Qwen3-32B.}}
\label{tab:app_tasks_qwen3_32b—part}
\footnotesize
\setlength{\tabcolsep}{3pt}
\renewcommand{\arraystretch}{1.10}
\begin{tabular}{@{}llS[table-format=2.2]S[table-format=2.2]S[table-format=2.2]S[table-format=2.2]S[table-format=2.2]S[table-format=2.2]S[table-format=2.2]@{}}
\toprule
\multirow{2}{*}[-2.5pt]{Avg. bit} & \multirow{2}{*}[-2.5pt]{Method} & \multicolumn{6}{c}{Zero-shot accuracy (\%)} & \\
\cmidrule(lr){3-8}
 & & \multicolumn{1}{c}{ARC-C} & \multicolumn{1}{c}{ARC-E} & \multicolumn{1}{c}{Hella.} & \multicolumn{1}{c}{PIQA} & \multicolumn{1}{c}{Wino.} & \multicolumn{1}{c}{BoolQ} & \multicolumn{1}{c}{Avg.} \\
\midrule
16 & FP reference & 60.84 & 82.91 & 82.65 & 81.77 & 73.01 & 86.39 & 77.93 \\
\midrule
2 & RTN & 26.54 & 30.51 & 30.35 & 53.32 & 50.67 & 39.63 & 38.50 \\
2 & GPTQ & 27.05 & 32.58 & 40.44 & 55.44 & 51.07 & 52.72 & 43.22 \\
2 & SliM & \underline{35.41} & \underline{49.54} & \underline{61.76} & \underline{67.08} & \underline{60.77} & \underline{72.81} & \underline{57.90} \\
\rowcolor{gray!15}2 & DepthQuant & \textbf{48.89} & \textbf{71.63} & \textbf{70.04} & \textbf{74.10} & \textbf{66.30} & \textbf{85.96} & \textbf{69.49} \\
\midrule
2.5 & SignRoundV2 & \underline{54.78} & \underline{78.54} & 72.98 & 77.53 & \textbf{71.67} & \textbf{87.06} & \underline{73.76} \\
2.5 & AMQ & 54.44 & \textbf{78.62} & \underline{74.06} & \underline{77.64} & 65.27 & 74.65 & 70.78 \\
\rowcolor{gray!15}2.5 & DepthQuant & \textbf{57.42} & 78.28 & \textbf{78.42} & \textbf{78.56} & \underline{71.27} & \underline{86.42} & \textbf{75.06} \\
\bottomrule
\end{tabular}
\end{table}
\section{Experiments}
\label{sec:experiments}

\subsection{Experimental setup}

We evaluate weight-only post-training quantization with group size 128, candidate bits
$\{2,3,4\}$ (main) and $\{1,2,3\}$ (extreme low-bit), and $K=8$ shared
probes. Calibration uses 128 samples of 2048 tokens
from the training split of \mbox{WikiText-2 \citep{merity2017wikitext}}. Candidates use asymmetric min--max RTN without sequential compensation; Full-Depth
Allocation prices budget states with GPTQ.
For every model and precision, Full-Depth Allocation uses cap $c=0.10$, preserves
the Stage-1 parameter-bit count exactly, and prices reachable layer states on
disjoint WikiText-2 sequences (Appendix~\ref{app:implementation}). Per-row refinement
searches the fixed $\tau$ grid.

\paragraph{Models and Evaluation.}
We evaluate on eight models: Qwen2.5-7B, Qwen2.5-14B, Qwen3-4B, Qwen3-8B,
Qwen3-32B \citep{yang2025qwen3}, Llama-3.1-8B \citep{dubey2024llama3},
Llama-2-13B \citep{touvron2023llama2}, and Gemma-2-9B
\citep{gemma2024gemma2}.


\begin{table}[t]
\centering
\footnotesize
\renewcommand{\arraystretch}{1.00}
\setlength{\tabcolsep}{5pt}
\caption{\textbf{WikiText-2 and C4 perplexity ($\downarrow$) for the main mixed-precision results.}}
\label{tab:main_ppl}
\resizebox{\linewidth}{!}{
\begin{tabular}{cc|cccccccc}
\toprule
\multirow{2}{*}[-2.5pt]{\textsc{Bit}} & \multirow{2}{*}[-2.5pt]{\textsc{Method}} & \multicolumn{2}{|c}{Qwen3-4B} & \multicolumn{2}{c}{Qwen3-8B} & \multicolumn{2}{c}{Qwen3-32B} & \multicolumn{2}{c}{Qwen2.5-7B} \\
\cmidrule(lr){3-4} \cmidrule(lr){5-6} \cmidrule(lr){7-8} \cmidrule(lr){9-10}
 & & \multicolumn{1}{c}{Wiki} & \multicolumn{1}{c}{C4} & \multicolumn{1}{c}{Wiki} & \multicolumn{1}{c}{C4} & \multicolumn{1}{c}{Wiki} & \multicolumn{1}{c}{C4} & \multicolumn{1}{c}{Wiki} & \multicolumn{1}{c}{C4} \\
\midrule
16 & FP reference & 13.64 & 19.83 & 9.72 & 15.42 & 7.61 & 12.45 & 6.85 & 11.88 \\
\midrule
\multirow{3}{*}{2.5} & SignRoundV2\citep{cheng2025signroundv2} & 33.30 & 35.27 & 21.07 & 24.04 & 13.19 & 21.12 & 11.10 & 17.18 \\
 & AMQ\citep{lee2025amq} & \underline{27.10} & \underline{34.93} & \underline{16.18} & \underline{23.27} & \underline{10.56} & \underline{16.02} & \underline{10.10} & \underline{16.02} \\
\rowcolor{gray!15} & DepthQuant & \textbf{16.10} & \textbf{25.27} & \textbf{12.13} & \textbf{20.20} & \textbf{8.94} & \textbf{15.40} & \textbf{8.31} & \textbf{15.53} \\
\midrule
\multirow{6}{*}{3} & RTN & 22.51 & 33.23 & 13.50 & 20.82 & 24.30 & 34.81 & 12.09 & 18.40 \\
 & GPTQ\citep{frantar2022gptq} & \underline{15.42} & 22.72 & \underline{11.03} & \underline{17.72} & 8.93 & 14.94 & 7.83 & 13.66 \\
 & SliM\citep{huang2024slimllm} & 15.52 & \underline{22.42} & 11.50 & 18.38 & \underline{8.43} & 13.90 & \underline{7.67} & 13.44 \\
 & SignRoundV2\citep{cheng2025signroundv2} & 19.43 & 26.82 & 13.11 & 19.68 & 10.42 & 15.93 & 9.30 & 15.36 \\
 & AMQ\citep{lee2025amq} & 17.40 & 24.18 & 11.98 & 18.04 & 8.79 & \underline{13.87} & 7.95 & \underline{13.22} \\
\rowcolor{gray!15} & DepthQuant & \textbf{14.50} & \textbf{21.54} & \textbf{10.64} & \textbf{17.09} & \textbf{8.19} & \textbf{13.68} & \textbf{7.45} & \textbf{13.10} \\
\specialrule{0.6pt}{0pt}{\belowrulesep}
\multirow{2}{*}[-2.5pt]{Bit} & \multirow{2}{*}[-2.5pt]{Method} & \multicolumn{2}{|c}{Qwen2.5-14B} & \multicolumn{2}{c}{Llama3.1-8B} & \multicolumn{2}{c}{Llama2-13B} & \multicolumn{2}{c}{Gemma2-9B} \\
\cmidrule(lr){3-4} \cmidrule(lr){5-6} \cmidrule(lr){7-8} \cmidrule(lr){9-10}
 & & \multicolumn{1}{c}{Wiki} & \multicolumn{1}{c}{C4} & \multicolumn{1}{c}{Wiki} & \multicolumn{1}{c}{C4} & \multicolumn{1}{c}{Wiki} & \multicolumn{1}{c}{C4} & \multicolumn{1}{c}{Wiki} & \multicolumn{1}{c}{C4} \\
\midrule
16 & FP reference & 5.29 & 10.35 & 6.24 & 9.54 & 4.88 & 6.73 & 6.80 & 11.32 \\
\midrule
\multirow{3}{*}{2.5} & SignRoundV2\citep{cheng2025signroundv2} & 9.72 & 14.88 & 12.18 & 18.02 & 6.70 & 9.17 & \underline{9.36} & \underline{14.41} \\
 & AMQ\citep{lee2025amq} & \underline{8.46} & \underline{13.87} & \underline{11.69} & \underline{17.79} & \underline{6.17} & \textbf{8.48} & 9.60 & 15.22 \\
\rowcolor{gray!15} & DepthQuant & \textbf{7.07} & \textbf{12.97} & \textbf{8.98} & \textbf{16.30} & \textbf{5.78} & \underline{8.73} & \textbf{8.06} & \textbf{14.21} \\
\midrule
\multirow{6}{*}{3} & RTN & 7.63 & 12.97 & 10.87 & 17.05 & 5.52 & 7.58 & 8.68 & 13.74 \\
 & GPTQ\citep{frantar2022gptq} & 6.69 & 12.03 & 14.56 & 15.67 & 5.33 & 7.58 & 7.49 & 12.73 \\
 & SliM\citep{huang2024slimllm} & \underline{6.45} & 11.80 & \underline{7.58} & 13.27 & \underline{5.26} & 7.51 & \underline{7.39} & \underline{12.58} \\
 & SignRoundV2\citep{cheng2025signroundv2} & 8.57 & 13.65 & 10.23 & 15.70 & 5.51 & 7.55 & 7.93 & 12.66 \\
 & AMQ\citep{lee2025amq} & 6.60 & \underline{11.50} & 7.98 & \textbf{12.57} & 5.34 & \textbf{7.30} & 7.88 & 12.74 \\
\rowcolor{gray!15} & DepthQuant & \textbf{6.22} & \textbf{11.35} & \textbf{7.33} & \underline{13.01} & \textbf{5.23} & \underline{7.43} & \textbf{7.24} & \textbf{12.28} \\
\bottomrule
\end{tabular}}
\par\vspace{1.25ex}
{\footnotesize\raggedright \textbf{Notes.} The FP reference is the unquantized model and is excluded from ranking. Bit denotes the average bit. AMQ is reported at its native effective budgets of 2.75 and 3.25~bit. Bold and underlined mark the best and second-best values per model and budget.\par}
\end{table}

\begin{table}[h]
\centering
\footnotesize
\providecommand{\multirow}[3]{#3}
\renewcommand{\arraystretch}{1.10}
\setlength{\tabcolsep}{5pt}
\caption{\textbf{Main mixed-precision results}: zero-shot average accuracy (\%).}
\label{tab:main_results}
\begin{tabular}{@{}clS[table-format=2.2]S[table-format=2.2]S[table-format=2.2]S[table-format=2.2]S[table-format=2.2]S[table-format=2.2]S[table-format=2.2]S[table-format=2.2]@{}}
\toprule
\multirow{2}{*}[-2.5pt]{Avg. bit} & \multirow{2}{*}[-2.5pt]{Method} & \multicolumn{3}{c}{Qwen3} & \multicolumn{2}{c}{Qwen2.5} & \multicolumn{2}{c}{Llama} & \multicolumn{1}{c}{Gemma}\\
\cmidrule(lr){3-5} \cmidrule(lr){6-7} \cmidrule(lr){8-9} \cmidrule(lr){10-10}
 & & \multicolumn{1}{c}{4B} & \multicolumn{1}{c}{8B} & \multicolumn{1}{c}{32B} & \multicolumn{1}{c}{7B} & \multicolumn{1}{c}{14B} & \multicolumn{1}{c}{3.1-8B} & \multicolumn{1}{c}{2-13B} & \multicolumn{1}{c}{2-9B} \\
\midrule
16 & FP reference & 71.22 & 74.06 & 77.93 & 74.10 & 77.25 & 75.91 & 73.30 & 79.21 \\
\midrule
\multirow{3}{*}{2.5} & SignRoundV2 & \underline{60.43} & \underline{66.07} & \underline{73.76} & 67.20 & 70.86 & \textbf{66.85} & \underline{69.12} & \underline{72.51} \\
 & AMQ & 58.03 & 64.70 & 70.78 & \underline{67.50} & \underline{71.31} & \underline{66.80} & \textbf{69.71} & 70.64 \\
\rowcolor{gray!15}  & DepthQuant & \textbf{64.86} & \textbf{66.88} & \textbf{75.06} & \textbf{69.52} & \textbf{74.27} & 66.73 & 68.83 & \textbf{73.22} \\
\midrule
\multirow{6}{*}{3} & RTN & 58.86 & 66.57 & 68.97 & 67.00 & 73.50 & 67.11 & 71.03 & 75.40 \\
 & GPTQ & 63.13 & 69.51 & 73.98 & 70.34 & 75.28 & 66.59 & 71.62 & \underline{76.90} \\
 & SliM & 64.95 & 67.52 & 75.72 & 71.62 & 75.86 & 67.07 & 70.55 & 76.71 \\
 & SignRoundV2 & \underline{65.52} & \underline{71.64} & \underline{75.78} & \underline{71.65} & 72.65 & 70.82 & 71.75 & 76.65 \\
 & AMQ & 64.59 & 70.51 & 75.17 & 70.92 & \underline{76.39} & \underline{71.96} & \textbf{72.12} & 76.08 \\
\rowcolor{gray!15}  & DepthQuant & \textbf{67.37} & \textbf{71.95} & \textbf{76.80} & \textbf{72.98} & \textbf{76.48} & \textbf{72.54} & \underline{72.10} & \textbf{77.04} \\
\bottomrule
\end{tabular}
\par\vspace{1.25ex}
{\footnotesize\raggedright \textbf{Notes.} Notation follows Table~\ref{tab:main_ppl}. Bold and underlined mark the best and second-best values per model and budget; per-task values are in Appendix~\ref{app:experiment_tables}.\par}
\end{table}

All evaluations are zero-shot with the LM-Evaluation-Harness
\citep{gao2021framework} under the reporting convention of SignRoundV2
\citep{cheng2025signroundv2}, and perplexity is measured on the standard
evaluation splits of WikiText-2 and C4 \citep{raffel2020t5}.
We compare against RTN, GPTQ \citep{frantar2022gptq}, SliM
\citep{huang2024slimllm}, AMQ \citep{lee2025amq}, and SignRoundV2
\citep{cheng2025signroundv2}. We report DepthQuant's average weight precision excluding scales and zero points. Baselines follow their native budget conventions, with AMQ evaluated at effective budgets of 2.75 and 3.25~bits.

\subsection{Main results}

Tables~\ref{tab:app_tasks_qwen3_32b—part}, \ref{tab:main_ppl} and \ref{tab:main_results} report results from 2.0 to 3.0~bit.
DepthQuant attains the lowest or second-lowest perplexity on most evaluations,
lowering WikiText-2 perplexity by up to 40.6\% on Qwen3-4B at 2.5 bit relative to the strongest baseline and by 23.2\% on Llama-3.1-8B.
The same picture holds for downstream accuracy: DepthQuant ranks first in 13 and second in one of the 16 model–budget settings, improving
the six-task average by 2.96 points on Qwen2.5-14B at 2.5~bit and by
1.02 points on Qwen3-32B at 3~bit (1.13 points from its FP16 reference).

\begin{table}[h]
\centering
\footnotesize
\renewcommand{\arraystretch}{1.10}
\setlength{\aboverulesep}{0.55ex}
\setlength{\belowrulesep}{0.8ex}
\setlength{\tabcolsep}{5pt}
\caption{\textbf{WikiText-2 and C4 perplexity ($\downarrow$) at 2-bit average precision.}}
\label{tab:avg2_stress_ppl}
\begin{tabular}{lcccccccc}
\toprule
\multirow{2}{*}[-2.5pt]{Method} & \multicolumn{2}{c}{Qwen3-4B} & \multicolumn{2}{c}{Qwen3-8B} & \multicolumn{2}{c}{Qwen3-32B} & \multicolumn{2}{c}{Qwen2.5-7B} \\
\cmidrule(lr){2-3} \cmidrule(lr){4-5} \cmidrule(lr){6-7} \cmidrule(lr){8-9}
 & \multicolumn{1}{c}{Wiki} & \multicolumn{1}{c}{C4} & \multicolumn{1}{c}{Wiki} & \multicolumn{1}{c}{C4} & \multicolumn{1}{c}{Wiki} & \multicolumn{1}{c}{C4} & \multicolumn{1}{c}{Wiki} & \multicolumn{1}{c}{C4} \\
\midrule
RTN & 2.51e5 & 2.65e5 & 1.05e6 & 1.08e6 & 1.13e5 & 8.35e4 & 5.04e5 & 5.21e5 \\
GPTQ & 150.03 & 471.25 & 59.03 & 120.75 & 29.36 & 69.99 & 28.63 & 122.57 \\
SliM & \underline{29.37} & \underline{55.89} & \underline{26.28} & \underline{56.07} & \underline{13.81} & \underline{26.97} & \underline{14.84} & \underline{48.81} \\
\rowcolor{gray!15} DepthQuant & \textbf{21.72} & \textbf{37.60} & \textbf{18.67} & \textbf{40.39} & \textbf{12.04} & \textbf{23.48} & \textbf{12.69} & \textbf{31.83} \\
\specialrule{0.6pt}{0pt}{\belowrulesep}
\multirow{2}{*}[-2.5pt]{Method} & \multicolumn{2}{c}{Qwen2.5-14B} & \multicolumn{2}{c}{Llama3.1-8B} & \multicolumn{2}{c}{Llama2-13B} & \multicolumn{2}{c}{Gemma2-9B} \\
\cmidrule(lr){2-3} \cmidrule(lr){4-5} \cmidrule(lr){6-7} \cmidrule(lr){8-9}
 & \multicolumn{1}{c}{Wiki} & \multicolumn{1}{c}{C4} & \multicolumn{1}{c}{Wiki} & \multicolumn{1}{c}{C4} & \multicolumn{1}{c}{Wiki} & \multicolumn{1}{c}{C4} & \multicolumn{1}{c}{Wiki} & \multicolumn{1}{c}{C4} \\
\midrule
RTN & 8.12e4 & 8.98e4 & 7.52e5 & 2.96e5 & 122.35 & 131.75 & 1.69e4 & 6.19e3 \\
GPTQ & 26.46 & 77.49 & 275.50 & 8.35e3 & 14.04 & 26.23 & 20.65 & 60.39 \\
SliM & \underline{13.63} & \underline{25.87} & \underline{30.12} & \underline{171.87} & \underline{9.26} & \underline{18.60} & \underline{13.62} & \underline{31.20} \\
\rowcolor{gray!15} DepthQuant & \textbf{11.32} & \textbf{22.69} & \textbf{26.18} & \textbf{124.92} & \textbf{8.17} & \textbf{13.84} & \textbf{12.48} & \textbf{26.51} \\
\bottomrule
\end{tabular}
\par\vspace{1.25ex}
{\footnotesize\raggedright \textbf{Notes.} RTN/GPTQ use uniform 2-bit weights; SliM uses its native 2-bit configuration, and DepthQuant refines low-bit ranges. AMQ and SignRoundV2 are compared at mixed-precision budgets. Values $\geq 10^3$ use exponent notation; bold/underlined indicate best/second-best.\par}
\end{table}

\begin{table}[h]
\centering
\normalsize
\renewcommand{\arraystretch}{1.10}
\setlength{\aboverulesep}{0.55ex}
\setlength{\belowrulesep}{0.8ex}
\setlength{\tabcolsep}{7pt}
\caption{\textbf{Zero-shot average accuracy (\%) at 2-bit average precision.}}
\label{tab:avg2_stress_zs}
\begin{tabular}{lcccc}
\toprule
Method & Qwen3-4B & Qwen3-8B & Qwen3-32B & Qwen2.5-7B \\
\midrule
RTN & 37.11 & 37.51 & 38.50 & 38.33 \\
GPTQ & 37.40 & 37.47 & 43.22 & 41.29 \\
SliM & \underline{44.10} & \underline{46.05} & \underline{57.90} & \underline{48.65} \\
\rowcolor{gray!15} DepthQuant & \textbf{51.18} & \textbf{57.12} & \textbf{69.49} & \textbf{57.75} \\
\midrule
Method & Qwen2.5-14B & Llama3.1-8B & Llama2-13B & Gemma2-9B \\
\midrule
RTN & 37.70 & 35.80 & 39.36 & 40.33 \\
GPTQ & 42.57 & \underline{36.58} & 39.50 & 48.33 \\
SliM & \underline{55.11} & 36.16 & \underline{48.97} & \underline{55.93} \\
\rowcolor{gray!15} DepthQuant & \textbf{63.82} & \textbf{41.15} & \textbf{54.49} & \textbf{60.58} \\
\bottomrule
\end{tabular}
\par\vspace{1.25ex}
{\footnotesize\raggedright \textbf{Notes.} The same setting as Table~\ref{tab:avg2_stress_ppl}; per-task values are in Appendix~\ref{app:experiment_tables}. Bold and underlined mark the best and second-best values within each model.\par}
\end{table}

We further test the extreme low-bit regime at 2~bit over the
candidate set $\{1,2,3\}$ and refine the ranges of W1/W2 against uniform RTN,
GPTQ, and SliM's native low-bit configuration. 
Among the methods in Table~\ref{tab:avg2_stress_ppl}, DepthQuant attains the lowest perplexity on both WikiText-2 and C4 for every model; relative to the stronger mixed-precision baseline SliM it lowers WikiText-2 perplexity by 29.0\% on Qwen3-8B and C4 perplexity by 34.8\% on Qwen2.5-7B.
The downstream results are consistent (Table~\ref{tab:avg2_stress_zs}):
DepthQuant attains the highest six-task zero-shot accuracy among the methods in this table on every reported model, improving over the strongest baseline by 4.57--11.59 points; on Qwen3-32B it rises from 57.90\% with
SliM to 69.49\%, retaining 89.2\% of its FP16 average, and a gap to full precision remains at this budget.
In a separate 2-bit comparison, uniform SignRoundV2 W2A16 achieves lower
C4 perplexity and higher six-task zero-shot accuracy than DepthQuant on
Qwen3-8B and Qwen2.5-7B (Table~\ref{tab:revision_baselines}).

\begin{table}[h]
\centering
\small
\renewcommand{\arraystretch}{1.06}
\setlength{\tabcolsep}{3pt}
\caption{\textbf{Component analysis at a requested average of 3~bit.}}
\label{tab:modules_avg3}
\resizebox{\textwidth}{!}{%
\begin{tabular}{@{}llrlrlrl@{}}
\toprule
Model & Configuration & Wiki & & C4 & & ZS (\%) & \\
\midrule
Qwen3-8B & Short-Depth Response Scoring & 10.80 & & 17.55 & & 69.79 & \\
 & $+$ Full-Depth Allocation & 10.79& ($-0.01$) & 17.23& ($-0.32$) & 69.99& ($+0.20$) \\
\rowcolor{gray!8} & $+$ per-row range refinement (DepthQuant) & \textbf{10.64}& ($-0.16$) & \textbf{17.09}& ($-0.46$) & \textbf{71.95}& ($+2.16$) \\
\midrule
Qwen3-32B & Short-Depth Response Scoring & 8.65 & & 14.66 & & 73.26 & \\
 & $+$ Full-Depth Allocation & 8.56& ($-0.09$) & 14.31& ($-0.35$) & 74.55& ($+1.29$) \\
\rowcolor{gray!8} & $+$ per-row range refinement (DepthQuant) & \textbf{8.19}& ($-0.46$) & \textbf{13.68}& ($-0.98$) & \textbf{76.80}& ($+3.54$) \\
\midrule
Llama-2-13B & Short-Depth Response Scoring & 5.27 & & 7.50 & & 71.26 & \\
 & $+$ Full-Depth Allocation & 5.27& ($0.00$) & 7.48& ($-0.02$) & 71.32& ($+0.06$) \\
\rowcolor{gray!8} & $+$ per-row range refinement (DepthQuant) & \textbf{5.23}& ($-0.04$) & \textbf{7.43}& ($-0.07$) & \textbf{72.10}& ($+0.84$) \\
\bottomrule
\end{tabular}}
\par\vspace{1ex}
{\footnotesize\raggedright \textbf{Notes.} Wiki and C4 are perplexity
($\downarrow$) and ZS the six-task average ($\uparrow$). Each block adds one
refinement to the row above it; bold marks the best value of each block, and the
shaded row is the complete method.\par}
\end{table}

\begin{table}[!ht]
\centering
\caption{\textbf{Scoring-signal comparison at a requested average of 2~bit.} Each block
keeps the range refinement fixed and varies only the signal that ranks the
candidate precision.}
\label{tab:score_avg2}
\small
\renewcommand{\arraystretch}{1.08}
\begin{tabular}{@{}l p{0.36\linewidth} rrr r@{}}
\toprule
Model & Scoring signal & Wiki & C4 & ZS (\%) & Bits \\
\midrule
Qwen3-4B & Short-Depth Response Scoring & \textbf{22.44} & \textbf{38.59} & \textbf{51.25} & 2.0010 \\
 & Local reconstruction error & 411.28 & 1689.81 & 36.36 & 2.0010 \\
 & Random priorities (three draws) & 286.87 & 788.76 & 36.31 & 2.0011 \\
\midrule
Llama-2-13B & Short-Depth Response Scoring & \textbf{8.27} & \textbf{14.34} & \textbf{47.67} & 2.0002 \\
 & Local reconstruction error & 138.92 & 780.43 & 36.52 & 2.0006 \\
 & Random priorities (three draws) & 250.37 & 570.01 & 36.79 & 2.0006 \\
\bottomrule
\end{tabular}
\par\vspace{3pt}
{\footnotesize\raggedright \textbf{Notes.}
All configurations use candidate bits $\{1,2,3\}$ with Full-Depth Allocation
disabled and per-row range refinement applied to W1/W2.
Random baselines are averaged over three draws.\par}
\end{table}

\subsection{Ablation studies}

Table~\ref{tab:modules_avg3} adds Full-Depth Allocation and per-row refinement to Short-Depth Response Scoring on Qwen3-8B, Qwen3-32B, and Llama-2-13B at 3~bit. The complete method leads each block, raising six-task accuracy by 2.16, 3.54, and 0.84 points. Appendix~\ref{app:ablations} then varies the allocation settings one at a time: moving the probe count $K$ and the cap $c$ changes the six-task average by at most 1.9 and 1.4 points and the C4 perplexity by at most $0.69$ ($0.03$ on Qwen2.5-7B), so the reported $K=8$ and $c=0.10$ are near-best (Tables~\ref{tab:probe_count} and~\ref{tab:cap_sweep}); the same appendix reports the scoring-signal control and the range and horizon diagnostics. At 2~bit the scoring comparison is sharper: the response score leads the local reconstruction error and random priorities by more than ten points of six-task average on both models (Table~\ref{tab:score_avg2}; see Appendix~\ref{app:ablations}
for further experimental details). With Full-Depth Allocation disabled and range refinement fixed, this comparison isolates the scoring signal. Appendix~\ref{app:runtime_scale} reports scaling and deployment; Appendix~\ref{app:validation}, scoring and allocation diagnostics; Appendix~\ref{app:additional_comparisons}, robustness and additional comparisons.

\section{Conclusion}
\label{sec:conclusion}

DepthQuant allocates weight-only mixed precision using quantization errors'
propagated responses rather than local magnitude alone. Short-Depth Response
Scoring constructs within-layer allocation paths from one-layer-deeper responses.
Full-Depth Allocation uses model-output KL divergence to redistribute precision
along these paths while preserving the total parameter-bit budget. Per-row range
refinement then minimizes local weight-reconstruction error with the bit map
fixed. This design combines short-depth sensitivity, full-depth allocation, and
local reconstruction. Across eight models, DepthQuant ranks first or second in
six-task accuracy in 14 of 16 reported model--budget settings, with gains up to
11.6 points at 2~bit, supporting effective quantization at very low precision.

\clearpage
\section*{AI Use Statement}

Generative AI tools were used solely for language polishing, including improving
grammar, clarity, and presentation. They were not used for generating research
ideas, designing the methodology. All AI-assisted text was carefully reviewed
and revised by the authors. The authors take full responsibility for the final
content of this work.

\section*{Ethics Statement}

This work studies weight-only mixed-precision quantization for large language
models and does not involve human-subject studies, collection of personal data,
or deployment in sensitive application domains. We use publicly available
pretrained models, datasets, and evaluation benchmarks following their respective
licenses and standard research protocols. We do not identify additional ethical
concerns specific to the proposed methodology.

\section*{Reproducibility Statement}

We provide the complete formulation of DepthQuant, including the scoring rule,
the allocation process, and the per-row range search, in
Section~\ref{sec:method}, together with its full procedure as
Algorithm~\ref{alg:method} in Appendix~\ref{app:algorithm} and the proof of our
theoretical result in Appendix~\ref{app:proofs}. All calibration and evaluation
choices, including the group size, the candidate bit widths, the probe count,
the redistribution cap, and the calibration sets, are documented in
Section~\ref{sec:experiments}; Appendix~\ref{app:experiment_tables} reports the
full per-task results for every model and budget,
Appendix~\ref{app:ablations} the parameter and horizon diagnostics behind the
sensitivity analysis, and Appendix~\ref{app:implementation} the configuration and
measured cost of the reported runs. Source code is
included in the supplementary materials to facilitate reproduction.

 

\bibliography{references}
\bibliographystyle{iclr2027_conference}

\clearpage
\appendix
\FloatBarrier
\raggedbottom
\section*{Appendix Contents}
\begin{itemize}
    \setlength{\itemsep}{2pt}
    \setlength{\parskip}{0pt}
    \item \ref{app:algorithm} \textbf{Full Procedure.} Three-stage pseudocode.
    \item \ref{app:proofs} \textbf{Proof of Lemma~\ref{lem:vjp_unbiased}.}
    \item \ref{app:experiment_tables} \textbf{Per-task Zero-shot Results.} Detailed results across eight models.
    \item \ref{app:ablations} \textbf{Additional Ablation Results.} Parameter studies and diagnostic experiments.
    \item \ref{app:implementation} \textbf{Implementation and Cost.} Implementation details and computational costs.
    \item \ref{app:runtime_scale} \textbf{Runtime and Scaling.} Offline cost, 70B results, and packed inference.
    \item \ref{app:validation} \textbf{Scoring and Allocation Validation.} Ranking, joint quantization, and budget resolution.
    \item \ref{app:additional_comparisons} \textbf{Robustness and Additional Comparisons.} Seeds, common backends, baselines, and MMLU.
\end{itemize}

\section{Full Procedure}
\label{app:algorithm}

Algorithm~\ref{alg:method} lists the three stages of the method in the order
in which they are executed. Short-Depth Response Scoring (Stage 1) scores every
candidate by the propagated response of its perturbation and freezes one
allocation path per layer together with the Stage-1 state; Full-Depth
Allocation (Stage 2) prices the reachable budget states at the model output
and moves bits between layers, keeping the parameter-bit count of the
resulting map exactly equal to the count frozen in Stage 1; the per-row
range refinement (Stage 3) searches the quantization parameters of each
assigned output row on the fixed range grid.

\begin{algorithm}[htbp]
\small
\caption{DepthQuant}
\label{alg:method}
\DontPrintSemicolon
\SetKwInput{KwIn}{Input}
\SetKwInput{KwOut}{Output}
\KwIn{FP model $f$; calibration data $\mathcal{D}$; candidate bits $\mathcal{B}$;
  requested average $\bar b_{\mathrm{req}}$;
  probe count $K$; cap $c$; range grid $\mathcal{T}$}
\KwOut{quantized model and its parameter-bit count}
\BlankLine
\textit{Stage 1: Short-Depth Response Scoring}\;
\ForEach{layer $\ell$}{
  \ForEach{precision unit $g$ and candidate bit $b\in\mathcal{B}$}{
    build the candidate perturbation $u_{\ell,g,b}$\;
    propagate it over the measurement horizon\;
    estimate its propagated response $\widehat C_{\ell,g}(b)$ with $K$ probes\;
  }
  build the allocation path $\pi_\ell$ by greedy gain per added bit\;
  select the Stage-1 state of $\pi_\ell$ nearest the requested budget\;
}
freeze the paths and their parameter-bit count $B_1$\;
\BlankLine
\textit{Stage 2: Full-Depth Allocation at the model output}\;
\ForEach{layer $\ell$}{
  collect the reachable states on $\pi_\ell$ with
  $|\widetilde b_{\ell,s}-\bar b_{\mathrm{req}}|\le c$, together with the Stage-1 state\;
  \ForEach{such state $s$}{
    measure the response $k_{\ell,s}$ at the model output,
    with all other layers in full precision\;
  }
}
solve the exact-budget selection (\ref{eq:layer_dp}) and apply the chosen maps\;
\BlankLine
\textit{Stage 3: per-row range refinement}\;
\ForEach{output row $r$ of each assigned unit whose bit class is searched in this configuration}{
  pick $\tau\in\mathcal{T}$ minimizing the row's local weight-reconstruction error\;
  refit that row's affine scale, zero-point, and codes\;
}
\end{algorithm}
\FloatBarrier

\section{Proof of Lemma~\ref{lem:vjp_unbiased}}
\label{app:proofs}

Throughout this appendix, model weights, calibration examples, candidate
perturbations, and linearization points are fixed. Expectations are therefore
only over the Rademacher probes.

Fix a candidate $(\ell,g,b)$ and a calibration example $n$, and abbreviate
\begin{equation}
    u^{(n)}=u_{\ell,g,b}^{(n)},
    \qquad
    J^{(n)}=J_{\ell,g\rightarrow e}^{(n)},
    \qquad
    v^{(n)}=J^{(n)}u^{(n)}.
\end{equation}
The coordinates of a Rademacher vector $\xi_{n,k}$ are independent, have zero
mean, and have unit second moment. Consequently,
$\mathbb E[\xi_{n,k}\xi_{n,k}^{\top}]=I$, and
\begin{align}
    \mathbb E_{\xi}\!\left[
      \bigl(\xi_{n,k}^{\top}v^{(n)}\bigr)^2
    \right]
    &= (v^{(n)})^{\top}
       \mathbb E_{\xi}[\xi_{n,k}\xi_{n,k}^{\top}]v^{(n)} \notag \\
    &=\|v^{(n)}\|_2^2.
\end{align}
Linearity of expectation, rather than probe independence, is sufficient to
average this identity over the $N$ examples and $K$ probes. Hence
\begin{align}
    \mathbb E_{\xi}[\widehat C_{\ell,g}(b)]
    &=\frac{1}{NK}\sum_{n=1}^{N}\sum_{k=1}^{K}
      \mathbb E_{\xi}\!\left[
        \bigl(\xi_{n,k}^{\top}v^{(n)}\bigr)^2
      \right] \notag \\
    &=\frac1N\sum_{n=1}^{N}\|v^{(n)}\|_2^2
    =C_{\ell,g}(b),
\end{align}
which is Equation~\ref{eq:vjp_unbiased}.

The projected response does not require materializing either $J^{(n)}$ or
$v^{(n)}$, because
\begin{equation}
    \xi_{n,k}^{\top}v^{(n)}
    =\xi_{n,k}^{\top}J^{(n)}u^{(n)}
    =\bigl((J^{(n)})^{\top}\xi_{n,k}\bigr)^{\top}u^{(n)}.
\end{equation}
Reverse-mode differentiation evaluates $(J^{(n)})^{\top}\xi_{n,k}$ as one
vector--Jacobian product. Sharing a probe between candidates therefore changes
their covariance but not this candidate-wise expectation.

\FloatBarrier
\section{Per-task Zero-shot Results}
\label{app:experiment_tables}

The panels below give the per-task detail of the main results: one panel per
model, grouped by model family, each covering every budget at which that model is
reported. Rows are grouped by requested average precision and the first row of a
panel is the full-precision reference, which does not participate in the ranking.
The requested averages follow Section~\ref{sec:experiments}, where AMQ is reported
at its native effective budgets of 2.75 and 3.25~bit. Within a model and
budget, bold and underlined values are the best and second-best results and the
shaded row is DepthQuant.The average-2-bit rows belong to the stress test of
Section~\ref{sec:experiments}; the 2-bit rows compare uniform RTN and GPTQ, SliM’s native low-bit configuration, and DepthQuant. Table~\ref{tab:revision_baselines} reports uniform SignRoundV2 W2A16. The Avg.\ column is the
unweighted mean of the six task scores, computed before rounding. Corresponding
perplexities are in Tables~\ref{tab:main_ppl} and~\ref{tab:avg2_stress_ppl}.

\par\addvspace{6pt}
\noindent\begin{minipage}{\linewidth}
\centering
\captionsetup{type=table,hypcap=false}
\caption{Per-task zero-shot results for Qwen3-4B.}
\label{tab:app_tasks_qwen3_4b}
\label{tab:main_tasks}
\label{tab:appendix_avg2_tasks}
\footnotesize
\setlength{\tabcolsep}{3pt}
\renewcommand{\arraystretch}{0.96}
\begin{tabular}{@{}llS[table-format=2.2]S[table-format=2.2]S[table-format=2.2]S[table-format=2.2]S[table-format=2.2]S[table-format=2.2]S[table-format=2.2]@{}}
\toprule
\multirow{2}{*}[-2.5pt]{Avg. bit} & \multirow{2}{*}[-2.5pt]{Method} & \multicolumn{6}{c}{Zero-shot accuracy (\%)} & \\
\cmidrule(lr){3-8}
 & & \multicolumn{1}{c}{ARC-C} & \multicolumn{1}{c}{ARC-E} & \multicolumn{1}{c}{Hella.} & \multicolumn{1}{c}{PIQA} & \multicolumn{1}{c}{Wino.} & \multicolumn{1}{c}{BoolQ} & \multicolumn{1}{c}{Avg.} \\
\midrule
16 & FP reference & 54.10 & 78.62 & 68.45 & 74.92 & 66.14 & 85.11 & 71.22 \\
\midrule
2 & RTN & \underline{26.02} & 27.06 & 26.64 & 52.07 & 50.28 & 40.61 & 37.11 \\
2 & GPTQ & 25.17 & 26.60 & 26.45 & 52.56 & \underline{52.17} & 41.47 & 37.40 \\
2 & SliM & 25.68 & \underline{39.35} & \underline{39.70} & \underline{60.28} & 52.09 & \underline{47.49} & \underline{44.10} \\
\rowcolor{gray!15}2 & DepthQuant & \textbf{29.69} & \textbf{49.54} & \textbf{44.63} & \textbf{64.96} & \textbf{56.35} & \textbf{61.93} & \textbf{51.18} \\
\addlinespace[2pt]
2.5 & SignRoundV2 & \underline{38.91} & \underline{63.09} & 52.23 & \underline{69.91} & \underline{59.59} & \underline{78.87} & \underline{60.43} \\
2.5 & AMQ & 35.75 & 56.27 & \underline{52.24} & 68.39 & 57.38 & 78.13 & 58.03 \\
\rowcolor{gray!15}2.5 & DepthQuant & \textbf{45.65} & \textbf{68.94} & \textbf{58.30} & \textbf{71.93} & \textbf{61.17} & \textbf{83.18} & \textbf{64.86} \\
\addlinespace[2pt]
3 & RTN & 37.20 & 60.06 & 55.35 & 69.53 & 56.51 & 74.53 & 58.86 \\
3 & GPTQ & 41.98 & 65.19 & 62.37 & 72.36 & 61.33 & 75.57 & 63.13 \\
3 & SliM & 44.28 & 66.16 & \underline{62.87} & \underline{72.85} & 61.48 & 82.05 & 64.95 \\
3 & SignRoundV2 & \underline{45.82} & 66.20 & 61.57 & 72.80 & \textbf{64.56} & \underline{82.17} & \underline{65.52} \\
3 & AMQ & 44.62 & \underline{66.41} & 61.25 & 72.80 & 60.77 & 81.65 & 64.59 \\
\rowcolor{gray!15}3 & DepthQuant & \textbf{47.70} & \textbf{71.00} & \textbf{64.24} & \textbf{74.27} & \underline{63.06} & \textbf{83.94} & \textbf{67.37} \\
\bottomrule
\end{tabular}
\end{minipage}
\par\addvspace{6pt}

\par\addvspace{6pt}
\noindent\begin{minipage}{\linewidth}
\centering
\captionsetup{type=table,hypcap=false}
\caption{Per-task zero-shot results for Qwen3-8B.}
\label{tab:app_tasks_qwen3_8b}
\footnotesize
\setlength{\tabcolsep}{3pt}
\renewcommand{\arraystretch}{0.96}
\begin{tabular}{@{}llS[table-format=2.2]S[table-format=2.2]S[table-format=2.2]S[table-format=2.2]S[table-format=2.2]S[table-format=2.2]S[table-format=2.2]@{}}
\toprule
\multirow{2}{*}[-2.5pt]{Avg. bit} & \multirow{2}{*}[-2.5pt]{Method} & \multicolumn{6}{c}{Zero-shot accuracy (\%)} & \\
\cmidrule(lr){3-8}
 & & \multicolumn{1}{c}{ARC-C} & \multicolumn{1}{c}{ARC-E} & \multicolumn{1}{c}{Hella.} & \multicolumn{1}{c}{PIQA} & \multicolumn{1}{c}{Wino.} & \multicolumn{1}{c}{BoolQ} & \multicolumn{1}{c}{Avg.} \\
\midrule
16 & FP reference & 56.48 & 80.93 & 74.93 & 77.69 & 67.72 & 86.61 & 74.06 \\
\midrule
2 & RTN & 26.79 & 24.58 & 26.24 & 52.07 & 50.43 & 44.95 & 37.51 \\
2 & GPTQ & 26.37 & 27.44 & 29.44 & 51.52 & 47.83 & 42.23 & 37.47 \\
2 & SliM & \underline{26.96} & \underline{37.54} & \underline{43.09} & \underline{60.17} & \underline{52.96} & \underline{55.57} & \underline{46.05} \\
\rowcolor{gray!15}2 & DepthQuant & \textbf{33.62} & \textbf{57.70} & \textbf{51.15} & \textbf{67.52} & \textbf{58.33} & \textbf{74.40} & \textbf{57.12} \\
\addlinespace[2pt]
2.5 & SignRoundV2 & \underline{44.80} & \textbf{73.57} & 59.62 & \textbf{73.67} & \textbf{64.48} & \underline{80.31} & \underline{66.07} \\
2.5 & AMQ & 41.55 & 66.33 & \underline{62.50} & 72.36 & 60.93 & \textbf{84.56} & 64.70 \\
\rowcolor{gray!15}2.5 & DepthQuant & \textbf{46.08} & \underline{73.15} & \textbf{65.72} & \underline{73.56} & \underline{63.77} & 78.99 & \textbf{66.88} \\
\addlinespace[2pt]
3 & RTN & 47.95 & 71.30 & 66.08 & 73.50 & 61.25 & 79.36 & 66.57 \\
3 & GPTQ & 50.77 & 72.73 & 70.40 & 75.08 & 64.25 & 83.85 & 69.51 \\
3 & SliM & 44.37 & 65.53 & 69.87 & 74.76 & 66.14 & 84.43 & 67.52 \\
3 & SignRoundV2 & \textbf{54.10} & \textbf{79.08} & 68.09 & 75.63 & \underline{67.09} & \textbf{85.87} & \underline{71.64} \\
3 & AMQ & 51.37 & 75.97 & \underline{70.50} & \underline{76.71} & 63.77 & 84.71 & 70.51 \\
\rowcolor{gray!15}3 & DepthQuant & \underline{53.07} & \underline{77.36} & \textbf{71.68} & \textbf{77.42} & \textbf{67.40} & \underline{84.74} & \textbf{71.95} \\
\bottomrule
\end{tabular}
\end{minipage}
\par\addvspace{6pt}

\par\addvspace{6pt}
\noindent\begin{minipage}{\linewidth}
\centering
\captionsetup{type=table,hypcap=false}
\caption{Per-task zero-shot results for Qwen3-32B.}
\label{tab:app_tasks_qwen3_32b}
\footnotesize
\setlength{\tabcolsep}{3pt}
\renewcommand{\arraystretch}{0.96}
\begin{tabular}{@{}llS[table-format=2.2]S[table-format=2.2]S[table-format=2.2]S[table-format=2.2]S[table-format=2.2]S[table-format=2.2]S[table-format=2.2]@{}}
\toprule
\multirow{2}{*}[-2.5pt]{Avg. bit} & \multirow{2}{*}[-2.5pt]{Method} & \multicolumn{6}{c}{Zero-shot accuracy (\%)} & \\
\cmidrule(lr){3-8}
 & & \multicolumn{1}{c}{ARC-C} & \multicolumn{1}{c}{ARC-E} & \multicolumn{1}{c}{Hella.} & \multicolumn{1}{c}{PIQA} & \multicolumn{1}{c}{Wino.} & \multicolumn{1}{c}{BoolQ} & \multicolumn{1}{c}{Avg.} \\
\midrule
16 & FP reference & 60.84 & 82.91 & 82.65 & 81.77 & 73.01 & 86.39 & 77.93 \\
\midrule
2 & RTN & 26.54 & 30.51 & 30.35 & 53.32 & 50.67 & 39.63 & 38.50 \\
2 & GPTQ & 27.05 & 32.58 & 40.44 & 55.44 & 51.07 & 52.72 & 43.22 \\
2 & SliM & \underline{35.41} & \underline{49.54} & \underline{61.76} & \underline{67.08} & \underline{60.77} & \underline{72.81} & \underline{57.90} \\
\rowcolor{gray!15}2 & DepthQuant & \textbf{48.89} & \textbf{71.63} & \textbf{70.04} & \textbf{74.10} & \textbf{66.30} & \textbf{85.96} & \textbf{69.49} \\
\addlinespace[2pt]
2.5 & SignRoundV2 & \underline{54.78} & \underline{78.54} & 72.98 & 77.53 & \textbf{71.67} & \textbf{87.06} & \underline{73.76} \\
2.5 & AMQ & 54.44 & \textbf{78.62} & \underline{74.06} & \underline{77.64} & 65.27 & 74.65 & 70.78 \\
\rowcolor{gray!15}2.5 & DepthQuant & \textbf{57.42} & 78.28 & \textbf{78.42} & \textbf{78.56} & \underline{71.27} & \underline{86.42} & \textbf{75.06} \\
\addlinespace[2pt]
3 & RTN & 52.30 & 73.32 & 67.57 & 74.70 & 64.96 & 80.98 & 68.97 \\
3 & GPTQ & 55.89 & 75.88 & 78.61 & 78.84 & 68.67 & 86.02 & 73.98 \\
3 & SliM & \underline{59.64} & 79.97 & \underline{80.44} & \textbf{80.69} & 70.96 & 82.60 & 75.72 \\
3 & SignRoundV2 & 58.11 & \underline{80.09} & 76.75 & 79.00 & \textbf{72.77} & \textbf{87.95} & \underline{75.78} \\
3 & AMQ & 56.66 & \underline{80.09} & 79.14 & 79.33 & 71.82 & 83.98 & 75.17 \\
\rowcolor{gray!15}3 & DepthQuant & \textbf{59.98} & \textbf{81.19} & \textbf{80.83} & \underline{79.38} & \underline{72.61} & \underline{86.82} & \textbf{76.80} \\
\bottomrule
\end{tabular}
\end{minipage}
\par\addvspace{6pt}
\par\addvspace{6pt}
\noindent\begin{minipage}{\linewidth}
\centering
\captionsetup{type=table,hypcap=false}
\caption{Per-task zero-shot results for Qwen2.5-7B.}
\label{tab:app_tasks_qwen25_7b}
\label{tab:main_tasks_others}
\footnotesize
\setlength{\tabcolsep}{3pt}
\renewcommand{\arraystretch}{0.96}
\begin{tabular}{@{}llS[table-format=2.2]S[table-format=2.2]S[table-format=2.2]S[table-format=2.2]S[table-format=2.2]S[table-format=2.2]S[table-format=2.2]@{}}
\toprule
\multirow{2}{*}[-2.5pt]{Avg. bit} & \multirow{2}{*}[-2.5pt]{Method} & \multicolumn{6}{c}{Zero-shot accuracy (\%)} & \\
\cmidrule(lr){3-8}
 & & \multicolumn{1}{c}{ARC-C} & \multicolumn{1}{c}{ARC-E} & \multicolumn{1}{c}{Hella.} & \multicolumn{1}{c}{PIQA} & \multicolumn{1}{c}{Wino.} & \multicolumn{1}{c}{BoolQ} & \multicolumn{1}{c}{Avg.} \\
\midrule
16 & FP reference & 50.85 & 77.44 & 78.96 & 79.76 & 72.93 & 84.68 & 74.10 \\
\midrule
2 & RTN & 25.68 & 25.29 & 25.27 & 50.00 & 51.30 & 52.45 & 38.33 \\
2 & GPTQ & 25.00 & 33.38 & 36.23 & 55.71 & 51.30 & 46.15 & 41.29 \\
2 & SliM & \underline{27.39} & \underline{42.80} & \underline{46.43} & \underline{61.86} & \underline{55.72} & \underline{57.68} & \underline{48.65} \\
\rowcolor{gray!15}2 & DepthQuant & \textbf{34.47} & \textbf{60.82} & \textbf{55.72} & \textbf{70.46} & \textbf{61.01} & \textbf{64.01} & \textbf{57.75} \\
\addlinespace[2pt]
2.5 & SignRoundV2 & 44.20 & 69.44 & 66.45 & 75.19 & \textbf{68.75} & \textbf{79.14} & 67.20 \\
2.5 & AMQ & \underline{45.73} & \underline{71.30} & \underline{70.87} & \underline{76.99} & 65.51 & 74.62 & \underline{67.50} \\
\rowcolor{gray!15}2.5 & DepthQuant & \textbf{47.95} & \textbf{74.24} & \textbf{71.37} & \textbf{77.97} & \underline{68.03} & \underline{77.55} & \textbf{69.52} \\
\addlinespace[2pt]
3 & RTN & 46.93 & 68.77 & 69.22 & 75.24 & 64.72 & 77.13 & 67.00 \\
3 & GPTQ & 47.44 & 72.81 & 75.30 & 78.29 & 66.85 & 81.35 & 70.34 \\
3 & SliM & \textbf{52.65} & \textbf{79.42} & 74.71 & 78.07 & 67.40 & 77.49 & 71.62 \\
3 & SignRoundV2 & 49.40 & \underline{76.73} & 72.98 & 77.75 & \underline{70.40} & 82.63 & \underline{71.65} \\
3 & AMQ & 47.35 & 72.60 & \underline{75.54} & \underline{79.11} & 67.64 & \underline{83.27} & 70.92 \\
\rowcolor{gray!15}3 & DepthQuant & \underline{50.68} & 76.56 & \textbf{76.24} & \textbf{79.16} & \textbf{71.03} & \textbf{84.22} & \textbf{72.98} \\
\bottomrule
\end{tabular}
\end{minipage}
\par\addvspace{6pt}

\par\addvspace{6pt}
\noindent\begin{minipage}{\linewidth}
\centering
\captionsetup{type=table,hypcap=false}
\caption{Per-task zero-shot results for Qwen2.5-14B.}
\label{tab:app_tasks_qwen25_14b}
\footnotesize
\setlength{\tabcolsep}{3pt}
\renewcommand{\arraystretch}{0.96}
\begin{tabular}{@{}llS[table-format=2.2]S[table-format=2.2]S[table-format=2.2]S[table-format=2.2]S[table-format=2.2]S[table-format=2.2]S[table-format=2.2]@{}}
\toprule
\multirow{2}{*}[-2.5pt]{Avg. bit} & \multirow{2}{*}[-2.5pt]{Method} & \multicolumn{6}{c}{Zero-shot accuracy (\%)} & \\
\cmidrule(lr){3-8}
 & & \multicolumn{1}{c}{ARC-C} & \multicolumn{1}{c}{ARC-E} & \multicolumn{1}{c}{Hella.} & \multicolumn{1}{c}{PIQA} & \multicolumn{1}{c}{Wino.} & \multicolumn{1}{c}{BoolQ} & \multicolumn{1}{c}{Avg.} \\
\midrule
16 & FP reference & 58.87 & 79.12 & 82.90 & 82.05 & 75.37 & 85.20 & 77.25 \\
\midrule
2 & RTN & 27.22 & 25.13 & 26.67 & 51.96 & 50.28 & 44.92 & 37.70 \\
2 & GPTQ & 24.49 & 34.60 & 35.93 & 56.75 & 53.35 & 50.31 & 42.57 \\
2 & SliM & \underline{32.76} & \underline{54.25} & \underline{53.51} & \underline{67.85} & \underline{59.27} & \underline{63.00} & \underline{55.11} \\
\rowcolor{gray!15}2 & DepthQuant & \textbf{39.76} & \textbf{66.08} & \textbf{63.29} & \textbf{73.34} & \textbf{64.72} & \textbf{75.75} & \textbf{63.82} \\
\addlinespace[2pt]
2.5 & SignRoundV2 & 49.23 & 76.30 & 71.02 & 77.09 & \underline{71.98} & \underline{79.51} & 70.86 \\
2.5 & AMQ & \underline{51.54} & \underline{77.78} & \underline{75.18} & \underline{79.43} & 71.35 & 72.57 & \underline{71.31} \\
\rowcolor{gray!15}2.5 & DepthQuant & \textbf{52.65} & \textbf{78.70} & \textbf{76.93} & \textbf{79.82} & \textbf{73.40} & \textbf{84.13} & \textbf{74.27} \\
\addlinespace[2pt]
3 & RTN & 54.78 & 77.10 & 77.96 & 79.05 & 70.96 & 81.16 & 73.50 \\
3 & GPTQ & 54.18 & 81.06 & 79.30 & 79.54 & 73.88 & \underline{83.70} & 75.28 \\
3 & SliM & 54.95 & 80.35 & \underline{79.91} & \textbf{81.50} & \textbf{75.61} & 82.84 & 75.86 \\
3 & SignRoundV2 & 49.66 & 74.62 & 75.13 & 79.16 & 74.59 & 82.72 & 72.65 \\
3 & AMQ & \underline{57.25} & \underline{82.28} & \underline{79.91} & 80.58 & 74.43 & \textbf{83.91} & \underline{76.39} \\
\rowcolor{gray!15}3 & DepthQuant & \textbf{58.02} & \textbf{82.58} & \textbf{80.24} & \underline{80.96} & \underline{75.53} & 81.56 & \textbf{76.48} \\
\bottomrule
\end{tabular}
\end{minipage}
\par\addvspace{6pt}

\par\addvspace{6pt}
\noindent\begin{minipage}{\linewidth}
\centering
\captionsetup{type=table,hypcap=false}
\caption{Per-task zero-shot results for Llama-3.1-8B.}
\label{tab:app_tasks_llama31_8b}
\footnotesize
\setlength{\tabcolsep}{3pt}
\renewcommand{\arraystretch}{0.96}
\begin{tabular}{@{}llS[table-format=2.2]S[table-format=2.2]S[table-format=2.2]S[table-format=2.2]S[table-format=2.2]S[table-format=2.2]S[table-format=2.2]@{}}
\toprule
\multirow{2}{*}[-2.5pt]{Avg. bit} & \multirow{2}{*}[-2.5pt]{Method} & \multicolumn{6}{c}{Zero-shot accuracy (\%)} & \\
\cmidrule(lr){3-8}
 & & \multicolumn{1}{c}{ARC-C} & \multicolumn{1}{c}{ARC-E} & \multicolumn{1}{c}{Hella.} & \multicolumn{1}{c}{PIQA} & \multicolumn{1}{c}{Wino.} & \multicolumn{1}{c}{BoolQ} & \multicolumn{1}{c}{Avg.} \\
\midrule
16 & FP reference & 54.95 & 82.45 & 79.33 & 81.12 & 74.51 & 83.12 & 75.91 \\
\midrule
2 & RTN & 23.81 & \underline{26.09} & \underline{26.27} & 50.92 & 48.15 & 39.57 & 35.80 \\
2 & GPTQ & \textbf{26.45} & 25.17 & 25.93 & 50.76 & 48.86 & \underline{42.32} & \underline{36.58} \\
2 & SliM & \underline{24.66} & \underline{26.09} & 25.91 & \underline{51.96} & \underline{50.51} & 37.83 & 36.16 \\
\rowcolor{gray!15}2 & DepthQuant & 21.33 & \textbf{34.13} & \textbf{32.14} & \textbf{55.88} & \textbf{52.33} & \textbf{51.10} & \textbf{41.15} \\
\addlinespace[2pt]
2.5 & SignRoundV2 & \underline{43.77} & 70.54 & 66.27 & \underline{74.92} & 67.09 & \textbf{78.53} & \textbf{66.85} \\
2.5 & AMQ & \textbf{44.11} & \textbf{70.96} & \textbf{68.25} & \textbf{75.19} & \textbf{69.06} & 73.24 & \underline{66.80} \\
\rowcolor{gray!15}2.5 & DepthQuant & 42.75 & \underline{70.54} & \underline{66.44} & 74.70 & \underline{68.03} & \underline{77.92} & 66.73 \\
\addlinespace[2pt]
3 & RTN & 45.05 & 70.75 & 71.01 & 75.19 & 67.25 & 73.43 & 67.11 \\
3 & GPTQ & 42.58 & 70.24 & 70.53 & 73.94 & 69.38 & 72.84 & 66.59 \\
3 & SliM & 41.89 & 68.94 & 71.39 & 76.50 & 68.59 & 75.14 & 67.07 \\
3 & SignRoundV2 & 50.26 & 73.86 & 71.01 & 76.66 & \underline{71.67} & \textbf{81.47} & 70.82 \\
3 & AMQ & \underline{50.60} & \underline{77.57} & \textbf{74.75} & \textbf{78.84} & 70.72 & 79.30 & \underline{71.96} \\
\rowcolor{gray!15}3 & DepthQuant & \textbf{52.05} & \textbf{77.69} & \underline{74.41} & \underline{78.18} & \textbf{72.93} & \underline{80.00} & \textbf{72.54} \\
\bottomrule
\end{tabular}
\end{minipage}
\par\addvspace{6pt}

\par\addvspace{6pt}
\noindent\begin{minipage}{\linewidth}
\centering
\captionsetup{type=table,hypcap=false}
\caption{Per-task zero-shot results for Llama-2-13B.}
\label{tab:app_tasks_llama2_13b}
\footnotesize
\setlength{\tabcolsep}{3pt}
\renewcommand{\arraystretch}{0.96}
\begin{tabular}{@{}llS[table-format=2.2]S[table-format=2.2]S[table-format=2.2]S[table-format=2.2]S[table-format=2.2]S[table-format=2.2]S[table-format=2.2]@{}}
\toprule
\multirow{2}{*}[-2.5pt]{Avg. bit} & \multirow{2}{*}[-2.5pt]{Method} & \multicolumn{6}{c}{Zero-shot accuracy (\%)} & \\
\cmidrule(lr){3-8}
 & & \multicolumn{1}{c}{ARC-C} & \multicolumn{1}{c}{ARC-E} & \multicolumn{1}{c}{Hella.} & \multicolumn{1}{c}{PIQA} & \multicolumn{1}{c}{Wino.} & \multicolumn{1}{c}{BoolQ} & \multicolumn{1}{c}{Avg.} \\
\midrule
16 & FP reference & 48.81 & 76.47 & 79.66 & 80.25 & 72.45 & 82.14 & 73.30 \\
\midrule
2 & RTN & 23.89 & 29.76 & 34.10 & 55.11 & 48.78 & 44.53 & 39.36 \\
2 & GPTQ & \underline{26.28} & 27.31 & 32.00 & 52.94 & 47.91 & 50.55 & 39.50 \\
2 & SliM & 25.51 & \underline{43.01} & \underline{45.54} & \underline{62.02} & \underline{53.43} & \underline{64.31} & \underline{48.97} \\
\rowcolor{gray!15}2 & DepthQuant & \textbf{32.08} & \textbf{54.21} & \textbf{51.62} & \textbf{65.40} & \textbf{54.30} & \textbf{69.33} & \textbf{54.49} \\
\addlinespace[2pt]
2.5 & SignRoundV2 & 42.41 & \textbf{71.89} & \underline{72.22} & \underline{77.04} & \textbf{71.03} & \underline{80.15} & \underline{69.12} \\
2.5 & AMQ & \textbf{43.94} & 70.92 & \textbf{75.18} & \textbf{77.48} & \underline{70.80} & 79.94 & \textbf{69.71} \\
\rowcolor{gray!15}2.5 & DepthQuant & \underline{43.17} & \underline{71.04} & 71.91 & 76.61 & 69.77 & \textbf{80.46} & 68.83 \\
\addlinespace[2pt]
3 & RTN & 46.25 & 73.48 & 77.24 & 78.84 & 71.59 & 78.81 & 71.03 \\
3 & GPTQ & \textbf{48.38} & 74.83 & 76.83 & \textbf{79.54} & \underline{72.30} & 77.86 & 71.62 \\
3 & SliM & 44.71 & 73.78 & 76.48 & 79.05 & 70.96 & 78.35 & 70.55 \\
3 & SignRoundV2 & 47.18 & \underline{75.08} & \underline{77.36} & 79.11 & 70.40 & \textbf{81.35} & 71.75 \\
3 & AMQ & 47.44 & 74.33 & \textbf{77.76} & \underline{79.49} & \textbf{72.38} & \underline{81.31} & \textbf{72.12} \\
\rowcolor{gray!15}3 & DepthQuant & \underline{47.95} & \textbf{76.73} & 77.13 & 79.16 & 71.19 & 80.46 & \underline{72.10} \\
\bottomrule
\end{tabular}
\end{minipage}
\par\addvspace{6pt}

\par\addvspace{6pt}
\noindent\begin{minipage}{\linewidth}
\centering
\captionsetup{type=table,hypcap=false}
\caption{Per-task zero-shot results for Gemma-2-9B.}
\label{tab:app_tasks_gemma2_9b}
\footnotesize
\setlength{\tabcolsep}{3pt}
\renewcommand{\arraystretch}{0.96}
\begin{tabular}{@{}llS[table-format=2.2]S[table-format=2.2]S[table-format=2.2]S[table-format=2.2]S[table-format=2.2]S[table-format=2.2]S[table-format=2.2]@{}}
\toprule
\multirow{2}{*}[-2.5pt]{Avg. bit} & \multirow{2}{*}[-2.5pt]{Method} & \multicolumn{6}{c}{Zero-shot accuracy (\%)} & \\
\cmidrule(lr){3-8}
 & & \multicolumn{1}{c}{ARC-C} & \multicolumn{1}{c}{ARC-E} & \multicolumn{1}{c}{Hella.} & \multicolumn{1}{c}{PIQA} & \multicolumn{1}{c}{Wino.} & \multicolumn{1}{c}{BoolQ} & \multicolumn{1}{c}{Avg.} \\
\midrule
16 & FP reference & 65.70 & 88.17 & 79.86 & 83.03 & 74.11 & 84.37 & 79.21 \\
\addlinespace[2pt]
2 & RTN & 23.55 & 31.19 & 34.12 & 55.66 & 49.33 & 48.13 & 40.33 \\
2 & GPTQ & 28.50 & 41.92 & 46.83 & 62.57 & 56.99 & 53.15 & 48.33 \\
2 & SliM & \underline{29.95} & \underline{54.50} & \underline{52.62} & \underline{67.25} & \textbf{63.69} & \underline{67.55} & \underline{55.93} \\
\rowcolor{gray!15}2 & DepthQuant & \textbf{35.15} & \textbf{67.72} & \textbf{57.68} & \textbf{71.27} & \underline{63.30} & \textbf{68.38} & \textbf{60.58} \\
\addlinespace[2pt]
2.5 & SignRoundV2 & 51.37 & \textbf{80.72} & \underline{72.21} & \textbf{79.11} & \underline{70.96} & \underline{80.70} & \underline{72.51} \\
2.5 & AMQ & \underline{51.88} & 79.12 & 71.58 & \underline{78.29} & 70.17 & 72.81 & 70.64 \\
\rowcolor{gray!15}2.5 & DepthQuant & \textbf{52.05} & \underline{79.63} & \textbf{73.22} & 78.24 & \textbf{71.82} & \textbf{84.34} & \textbf{73.22} \\
\addlinespace[2pt]
3 & RTN & \underline{60.15} & 83.88 & 75.06 & 79.82 & 73.01 & 80.49 & 75.40 \\
3 & GPTQ & \textbf{61.77} & \underline{85.27} & \underline{77.27} & 80.69 & 73.24 & 83.18 & \underline{76.90} \\
3 & SliM & 59.90 & 84.97 & 76.72 & \underline{81.50} & \underline{74.03} & 83.15 & 76.71 \\
3 & SignRoundV2 & 59.98 & \textbf{86.41} & 76.54 & 81.50 & 72.22 & \underline{83.24} & 76.65 \\
3 & AMQ & 58.62 & 83.92 & 76.62 & 80.85 & 73.64 & 82.81 & 76.08 \\
\rowcolor{gray!15}3 & DepthQuant & 59.56 & 84.47 & \textbf{77.81} & \textbf{81.61} & \textbf{74.11} & \textbf{84.68} & \textbf{77.04} \\
\bottomrule
\end{tabular}
\end{minipage}
\par\addvspace{6pt}

\FloatBarrier

\FloatBarrier
\section{Additional Ablation Results}
\label{app:ablations}

This appendix records the panels behind the sensitivity analysis of
Section~\ref{sec:experiments}. They share the protocol of
the main results: group size 128, the same calibration sets, and the same
evaluation harness. In every panel, Wiki and C4 are WikiText-2 and C4
perplexity ($\downarrow$) and ZS is the six-task zero-shot average in percent
($\uparrow$); Tables~\ref{tab:ablation_arms} and~\ref{tab:score_substitute} report
ZS only.

We write $d$ for the depth of the response measurement, counted in layers. The
reported configuration fixes $K=8$ shared probes, a redistribution cap of
$c=0.10$, a horizon of $d=2$, and a per-row range search. The panels below vary
one setting at a time at a requested average of 3~bit: first the probe count and
the redistribution cap on Qwen2.5-7B and Llama-3.1-8B
(Tables~\ref{tab:probe_count} and~\ref{tab:cap_sweep}), then the horizon and the
range rule (Table~\ref{tab:param_diagnostics}), which are kept separate because
they change different quantities.

\begin{table}[!htbp]
\centering
\centering
\footnotesize
\renewcommand{\arraystretch}{1.04}
\setlength{\tabcolsep}{6pt}
\caption{Probe count $K$ on two models at a requested average of 3~bit. The
shaded rows are the settings used for the reported results.}
\label{tab:probe_count}
\begin{tabular}{@{}llrrr@{}}
\toprule
Model & $K$ & Wiki & C4 & ZS (\%) \\
\midrule
Qwen2.5-7B & 1 & 7.45 & 13.10 & 72.03 \\
 & 4 & 7.45 & 13.10 & 72.13 \\
\rowcolor{gray!8} & 8 (reported) & 7.45 & 13.10 & \textbf{72.98} \\
 & 12 & 7.45 & \textbf{13.09} & 71.16 \\
\midrule
Llama-3.1-8B & 1 & \textbf{7.33} & \textbf{13.00} & 71.88 \\
 & 4 & 7.43 & 13.27 & 72.03 \\
\rowcolor{gray!8} & 8 (reported) & \textbf{7.33} & 13.01 & \textbf{72.54} \\
 & 12 & 7.35 & 13.69 & 72.32 \\
\bottomrule
\end{tabular}
\par\vspace{2pt}
{\footnotesize\raggedright \textbf{Notes.} Wiki and C4 are WikiText-2 and C4
perplexity ($\downarrow$); ZS is the six-task zero-shot average ($\uparrow$);
bold marks the best value of each column. The four rows of a model come from one
probe-count batch and share its range configuration, so the spread across the rows
measures the sensitivity to the probe count as a setting.\par}
\end{table}

\begin{table}[!htbp]
\centering
\centering
\footnotesize
\renewcommand{\arraystretch}{1.04}
\setlength{\tabcolsep}{6pt}
\caption{Redistribution cap $c$ on two models at a requested average of 3~bit.
The cap bounds the set of layer-budget states that Full-Depth Allocation may
price (Section~\ref{sec:c2}); the shaded rows are the settings used for the
reported results.}
\label{tab:cap_sweep}
\begin{tabular}{@{}llrrr@{}}
\toprule
Model & $c$ & Wiki & C4 & ZS (\%) \\
\midrule
Qwen2.5-7B & 0.05 & 7.48 & 13.12 & 71.79 \\
\rowcolor{gray!8} & 0.10 (reported) & \textbf{7.45} & \textbf{13.10} & 72.98 \\
 & 0.15 & \textbf{7.45} & \textbf{13.10} & \textbf{73.14} \\
\midrule
Llama-3.1-8B & 0.05 & \textbf{7.31} & \textbf{12.65} & 71.66 \\
\rowcolor{gray!8} & 0.10 (reported) & 7.33 & 13.01 & \textbf{72.54} \\
 & 0.15 & 7.34 & 13.07 & 71.55 \\
\bottomrule
\end{tabular}
\par\vspace{2pt}
{\footnotesize\raggedright \textbf{Notes.} Wiki and C4 are WikiText-2 and C4
perplexity ($\downarrow$); ZS is the six-task zero-shot average ($\uparrow$);
bold marks the best value of each column. The three rows of a model come from
one cap batch and share its range configuration.\par}
\end{table}

\begin{table}[!htb]
\centering
\caption{Measurement-horizon and range-rule diagnostics at a requested average
of 3~bit.}
\label{tab:param_diagnostics}
\small
\renewcommand{\arraystretch}{1.04}
\textbf{(A)} Horizon $d$ of the response measurement, counted in layers, with the
reported design at $d=2$ (the remainder of the source layer and the next layer).
\par\addvspace{3pt}
\begin{tabular}{@{}llrrr@{}}
\toprule
Model & $d$ & Wiki & C4 & ZS (\%) \\
\midrule
Qwen3-4B & 1 & 14.64 & 21.60 & 67.79 \\
 & 2 (reported) & 14.50 & 21.54 & 67.37 \\
 & 4 & 14.56 & 21.54 & 67.77 \\
\addlinespace[2pt]
Qwen2.5-7B & 1 & 7.41 & 13.04 & 72.21 \\
 & 2 (reported) & 7.45 & 13.10 & 72.98 \\
 & 4 & 7.46 & 13.12 & 71.60 \\
\bottomrule
\end{tabular}
\par\addvspace{8pt}
\textbf{(B)} Row-wise search against fixed per-bit range factors on Qwen2.5-7B: each factor is the mean selection of the per-row search, rounded to the grid; both rows keep the same bit map.
\par\addvspace{3pt}
\begin{tabular}{@{}lrrr@{}}
\toprule
Range rule & Wiki & C4 & ZS (\%) \\
\midrule
Fixed factor per bit ($.625/.825/.950$) & 7.55 & 13.82 & 72.86 \\
\rowcolor{gray!8}Per-row search (reported) & 7.45 & 13.10 & 72.98 \\
\bottomrule
\end{tabular}
\par\vspace{3pt}
{\footnotesize\raggedright \textbf{Notes.} Wiki and C4 are perplexity
($\downarrow$) and ZS is the six-task zero-shot average ($\uparrow$). In (A) the
reported rows are the main-table entries for the same model and budget; the panel
characterizes the horizon rather than establishing a universal optimum, since the
reported $d=2$ has the highest six-task average on Qwen2.5-7B but not on
Qwen3-4B, where $d=1$ and $d=4$ are higher. In (B) the comparison is between a per-row choice and one shared factor per bit class.\par}
\end{table}

\begin{table}[!htbp]
\centering
\small
\renewcommand{\arraystretch}{1.04}
\centering
\caption{Component analysis at a requested average of 3~bit with the two stages
separated. Each block starts from Short-Depth Response Scoring and adds the stage
or stages named in its configuration column; $\Delta$ is the complete method minus
Short-Depth Response Scoring alone.}
\label{tab:ablation_arms}
\small
\renewcommand{\arraystretch}{1.04}
\begin{tabular}{@{}l p{0.46\linewidth} rr@{}}
\toprule
Model & Configuration & ZS (\%) & $\Delta$ \\
\midrule
Qwen3-8B & Short-Depth Response Scoring & 69.79 & \\
 & $+$ Full-Depth Allocation & 69.99 & \\
 & $+$ per-row range refinement & 70.94 & \\
 & $+$ Full-Depth Allocation and per-row range refinement (DepthQuant) & \textbf{71.95} & $+2.16$ \\
\midrule
Qwen3-32B & Short-Depth Response Scoring & 73.26 & \\
 & $+$ Full-Depth Allocation & 74.55 & \\
 & $+$ per-row range refinement & 76.04 & \\
 & $+$ Full-Depth Allocation and per-row range refinement (DepthQuant) & \textbf{76.80} & $+3.54$ \\
\midrule
Llama-2-13B & Short-Depth Response Scoring & 71.26 & \\
 & $+$ Full-Depth Allocation & 71.32 & \\
 & $+$ per-row range refinement & 71.35 & \\
 & $+$ Full-Depth Allocation and per-row range refinement (DepthQuant) & \textbf{72.10} & $+0.84$ \\
\bottomrule
\end{tabular}
\par\vspace{3pt}
{\footnotesize\raggedright \textbf{Notes.} All entries are the six-task zero-shot
average in percent ($\uparrow$). The four configurations of a
block share the requested average of 3~bit and the total parameter-bit budget:
Full-Depth Allocation moves bits between layers under a fixed total, and the
per-row range refinement leaves the bit map unchanged. The complete method is the
main-table entry for the same model and budget, and the other three configurations
use the same calibration set and evaluation protocol.\par}

\end{table}

\par\addvspace{4pt}
Table~\ref{tab:ablation_arms} separates the two refinements on the three models of
Table~\ref{tab:modules_avg3}: each stage contributes on its own and again on top of
the other, so the ordering of Table~\ref{tab:modules_avg3} holds whichever stage is
applied first. Table~\ref{tab:score_substitute} asks whether the scoring
signal itself matters. With the range refinement fixed and Full-Depth Allocation
disabled, replacing the short-depth response score by the local reconstruction
error of the same candidates lowers the six-task average of Llama-3.1-8B by 6.9
points at the same budget, and replacing it by random priorities lowers it by
11.5. The reference row of Table~\ref{tab:score_substitute} is the reported
scoring signal with the range refinement and without the allocation stage, and
the three rows share the calibration set, the evaluation harness, and the
realized parameter-bit total to within $0.001$.

\begin{table}[!htbp]
\centering
\caption{Scoring-signal control on Llama-3.1-8B at a requested average of 3~bit.
All three rows hold the per-row range refinement fixed with Full-Depth Allocation
disabled, so the comparison isolates the signal that ranks the candidate
precision.}
\label{tab:score_substitute}
\small
\renewcommand{\arraystretch}{1.04}
\begin{tabular}{@{}lrr@{}}
\toprule
Scoring signal & ZS (\%) & $\Delta$ \\
\midrule
Short-Depth Response Scoring & \textbf{71.95} & --- \\
Local reconstruction error & 65.03 & $-6.92$ \\
Random priorities & 60.44 & $-11.51$ \\
\bottomrule
\end{tabular}
\par\vspace{3pt}
{\footnotesize\raggedright \textbf{Notes.} Six-task zero-shot average
($\uparrow$); $\Delta$ is relative to the reported signal. The
three rows share the calibration set, the evaluation harness, and the realized
parameter-bit total to within $0.001$. ``Local reconstruction error'' scores a
candidate by the reconstruction error of the corresponding module output, and
``random priorities'' draws a fixed random priority per group, so both rank the
candidates from information available within the module.\par}
\end{table}

\par\addvspace{4pt}
Table~\ref{tab:output_kl} measures the same comparison at the model output: for
each configuration it reports the divergence between the full-precision output
distribution and that of the jointly quantized model, so the ordering of the two
stages can be read on the deployed object and not only on a single layer.

\begin{table}[!htbp]
\centering
\caption{Output-distribution divergence at a requested average of 3~bit. Each
block lists the four configurations of the two stages.}
\label{tab:output_kl}
\small
\renewcommand{\arraystretch}{1.04}
\begin{tabular}{@{}l p{0.46\linewidth} r@{}}
\toprule
Model & Configuration & KL (nats/token) \\
\midrule
Qwen3-32B & Short-Depth Response Scoring & 0.2206 \\
 & $+$ Full-Depth Allocation & 0.2064 \\
 & $+$ per-row range refinement & 0.1564 \\
 & $+$ Full-Depth Allocation and per-row range refinement (DepthQuant) & \textbf{0.1495} \\
\midrule
Qwen3-8B & Short-Depth Response Scoring & 0.1840 \\
 & $+$ Full-Depth Allocation & 0.1759 \\
 & $+$ per-row range refinement & 0.1377 \\
 & $+$ Full-Depth Allocation and per-row range refinement (DepthQuant) & \textbf{0.1360} \\
\bottomrule
\end{tabular}
\par\vspace{3pt}
{\footnotesize\raggedright \textbf{Notes.} The divergence is measured from the
full-precision model to the quantized model over the full vocabulary, on 64
held-out WikiText-2 validation windows (131{,}008 predicted positions) whose
normalized lines do not overlap the calibration set; lower is better. The four
configurations of a block share the parameter-bit total, the calibration set, and
the evaluation protocol, and the complete method attains the lowest divergence in
each block.\par}
\end{table}

\par\addvspace{4pt}
Table~\ref{tab:score_avg2} repeats the comparison at a requested average of
2~bit, where the per-row range refinement is fixed on W1/W2 and only the signal
that ranks the candidates changes: on both models the response score leads the
local reconstruction error and the average of three random draws by more than ten
points of six-task average.

\par\addvspace{4pt}
The allocation ranks maps by the priced objective, a sum of isolated per-layer
divergences in which only one layer is quantized at a time, whereas the maps we
deploy quantize every layer at once, so the quantity of interest is their joint
divergence. Table~\ref{tab:proxy_rank} checks whether the cheap objective orders
maps in the same way as that measured divergence. On Qwen3-32B at a requested
average of 3~bit we build five maps on the same frozen allocation path, using four
random priority orders and one reversed order; the path admits its candidate changes
one at a time, so a different order gives a different map at the same budget. For
each map we report the priced objective and the divergence of the quantized model.
The five maps share one candidate domain, the same GPTQ backend, and the same
parameter-bit total ($93{,}627{,}613{,}184$ bits, realized $3.0003$); the range
search is left off, so both scores are read on the same objects. Within this domain
the two measures order the five maps identically (Spearman and Kendall both $1.0$,
with no discordant pair), so the cheap objective does not mislead the selection
here. The reported allocation is not in the ranking, because it minimizes the priced
objective by construction; its measured divergence is $0.2064$, below all five
probes.

\begin{table}[!htbp]
\centering
\caption{Ordering check for the priced objective on Qwen3-32B at a requested
average of 3~bit.}
\label{tab:proxy_rank}
\small
\renewcommand{\arraystretch}{1.04}
\begin{tabular}{@{}lrr@{}}
\toprule
Map & Priced objective & Output divergence \\
\midrule
random1 & 0.4301 & 0.2150 \\
random3 & 0.4313 & 0.2191 \\
random0 & 0.4313 & 0.2198 \\
random2 & 0.4402 & 0.2203 \\
reverse & 0.4789 & 0.2412 \\
\bottomrule
\end{tabular}
\par\vspace{3pt}
{\footnotesize\raggedright \textbf{Notes.} The two columns are not on one scale: the objective sums one isolated
cost per layer, whereas the divergence is measured once on the whole model, so only
their order is compared. The divergence is measured as in
Table~\ref{tab:output_kl}. The five maps are pre-registered probes chosen to spread
the priced objective, so the table checks the ordering within one candidate domain
rather than a population correlation.}
\end{table}
Because the allocation minimizes a sum of isolated layer costs, Table~\ref{tab:additivity}
measures how closely that sum follows the joint value when the corresponding layers are
quantized together.

\begin{table}[!htbp]
\centering
\caption{Additivity of the isolated costs on preselected layer pairs of
Llama-2-13B. Divergences are in $10^{-3}$ nats/token.}
\label{tab:additivity}
\small
\renewcommand{\arraystretch}{1.04}
\begin{tabular}{@{}llrrr@{}}
\toprule
Budget & Layer pair & Sum of isolated & Joint & Relative deviation \\
\midrule
3~bit & 0, 1 & 0.5761 & 0.5758 & $-0.055\%$ \\
 & 19, 20 & 3.6714 & 3.6837 & $+0.335\%$ \\
 & 0, 39 & 2.2422 & 2.2398 & $-0.108\%$ \\
\midrule
2.5~bit & 0, 1 & 1.2652 & 1.2663 & $+0.094\%$ \\
 & 19, 20 & 9.9951 & 10.3221 & $+3.271\%$ \\
 & 0, 39 & 6.6666 & 6.6664 & $-0.003\%$ \\
\bottomrule
\end{tabular}
\par\vspace{3pt}
{\footnotesize\raggedright \textbf{Notes.} For each pair the two layers are quantized
independently under a full-precision prefix with the quantized weights held fixed,
and the output divergence (full vocabulary, 64 held-out windows) is measured for
each layer alone and for the two together. Five of the six pairs agree to within
$0.34\%$; the middle adjacent pair at the tighter budget differs by $3.27\%$.
Because each layer is quantized on its
own here, unlike the sequential pass that produces the reported models, and the
divergence is averaged over windows, the agreement supports the sum as an ordering
signal for small groups of layers rather than a bound on the deviation of a fully
quantized network.\par}
\end{table}

Stage 1 ranks candidates by an estimated quantity rather than a measured one: the
probe estimate, in first order, of how far quantizing one group moves the response at
the observation point. Table~\ref{tab:linearization_audit} checks that estimate
against a direct measurement. On an early and a late layer of each reported
configuration we sample candidate groups---16 random groups per layer, plus up to
four that the reported allocation actually raises---and record for every sampled
candidate both its probe estimate and the change that the same depth-2 horizon
produces when only that group is quantized by the same rule and the other weights stay
in full precision. The allocation uses these numbers in two ways, so the audit reports
two agreement measures. The first is the ordering: whether the candidates that the
score ranks higher are also the ones that move the response more, which is what the
allocation compares within a layer. Panel~(A) gives this ordering for the response
energy and for the marginal gain per added parameter bit, as Spearman $\rho$ together
with the overlap of the best three and five candidates, and panel~(B) repeats the
energy $\rho$ separately for each bit width. The second is the magnitude, where a
first-order estimate is loosest: the median relative error of the energy ranges from
$11\%$ to $56\%$. The ordering of the marginal gain, which is what the allocation
ranks on, stays within $\rho$ $0.979$--$0.998$ in every row, and the energy ordering is
$0.972$--$0.999$. Panel~(B) separates the energy $\rho$ by bit width: it is $0.935$ or
above for the one-, two-, and three-bit classes and weakens only in the four-bit class,
where the perturbation is smallest ($\rho$ down to $0.669$), so the property that the
allocation relies on most is the one that the audit supports best. The audit is local---one group at a time, with the other weights in
full precision---and every row is a separate configuration, so candidates are compared
within a layer and rows not with one another.

\begin{table}[!htbp]
\centering
\caption{Agreement between the short-depth score and the measured forward change
at the observation point, on sampled candidates. $\rho$ is Spearman and each row
is one reported configuration.}
\label{tab:linearization_audit}
\small
\renewcommand{\arraystretch}{1.04}
\textbf{(A)} Response energy and marginal gain over all sampled candidates of a layer.
\par\addvspace{3pt}
\begin{tabular}{@{}llrrrrr@{}}
\toprule
Model & Layer & Energy $\rho$ & Gain $\rho$ & Gain top-3 & Gain top-5 & Rel.\ error \\
\midrule
Qwen3-4B (2~bit) & 9 & 0.998 & 0.992 & 3/3 & 5/5 & 11.4\% \\
 & 27 & 0.999 & 0.994 & 2/3 & 4/5 & 16.7\% \\
Qwen2.5-7B (3~bit) & 7 & 0.984 & 0.994 & 3/3 & 4/5 & 34.1\% \\
 & 21 & 0.985 & 0.989 & 3/3 & 5/5 & 36.7\% \\
Qwen3-8B (3~bit) & 8 & 0.992 & 0.995 & 2/3 & 5/5 & 29.3\% \\
 & 24 & 0.994 & 0.998 & 3/3 & 5/5 & 27.9\% \\
Llama-3.1-8B (3~bit) & 8 & 0.988 & 0.995 & 3/3 & 4/5 & 35.1\% \\
 & 24 & 0.972 & 0.979 & 1/3 & 5/5 & 55.5\% \\
Gemma-2-9B (2~bit) & 10 & 0.997 & 0.995 & 2/3 & 5/5 & 13.3\% \\
 & 31 & 0.996 & 0.992 & 2/3 & 3/5 & 18.4\% \\
Gemma-2-9B (3~bit) & 10 & 0.985 & 0.994 & 3/3 & 4/5 & 37.8\% \\
 & 31 & 0.990 & 0.997 & 3/3 & 5/5 & 36.2\% \\
\bottomrule
\end{tabular}
\par\addvspace{8pt}
\textbf{(B)} Energy $\rho$ by bit width; a dash marks a bit class that the
requested budget does not use.
\par\addvspace{3pt}
\begin{tabular}{@{}llrrrr@{}}
\toprule
Model & Layer & W1 & W2 & W3 & W4 \\
\midrule
Qwen3-4B & 9 & 0.991 & 0.989 & 0.995 & --- \\
 & 27 & 1.000 & 0.998 & 0.998 & --- \\
Qwen2.5-7B & 7 & --- & 0.989 & 0.962 & 0.826 \\
 & 21 & --- & 0.991 & 0.935 & 0.770 \\
Qwen3-8B & 8 & --- & 0.988 & 0.986 & 0.925 \\
 & 24 & --- & 0.985 & 0.988 & 0.956 \\
Llama-3.1-8B & 8 & --- & 0.992 & 0.986 & 0.782 \\
 & 24 & --- & 0.983 & 0.980 & 0.669 \\
Gemma-2-9B (2~bit) & 10 & 0.994 & 0.983 & 0.958 & --- \\
 & 31 & 0.979 & 0.993 & 0.982 & --- \\
Gemma-2-9B (3~bit) & 10 & --- & 0.991 & 0.958 & 0.865 \\
 & 31 & --- & 0.994 & 0.982 & 0.890 \\
\bottomrule
\end{tabular}
\par\vspace{3pt}
{\footnotesize\raggedright \textbf{Notes.} Predicted values are the recorded probe estimates; measured values
re-run the same depth-2 horizon with the group quantized by the same rule. Kendall's
$\tau$ is $0.887$--$0.982$ for the energy and $0.905$--$0.972$ for the gain, with at
most $5.6\%$ of pairs discordant; the energy $\tau$ falls to $0.55$ in the 4-bit
subset, where the perturbation is smallest, and every sampled step reduces the measured
response, so the audit concerns magnitudes and ordering. ``Rel.\ error'' is the median
of $|\mathrm{pred}-\mathrm{meas}|/\mathrm{meas}$ (quartiles $5$--$34\%$, $11$--$56\%$,
$31$--$76\%$); the gain ordering stays within $0.929$--$1.000$ across bit-width
pairs, and the output-injection path reproduces it to within $0.0021$ in $\rho$.\par}
\end{table}

Table~\ref{tab:candidate_kl} asks the same question one step further out. The previous
table compared the score with the change measured at the observation point; here it is
compared with the divergence of the model output, which is the quantity Stage~2
prices. For each sampled candidate we quantize only that candidate's group with the
same quantizer as the audit, keep the other weights in full precision, and measure the
divergence of the output distribution from the full-precision model on 64 held-out
WikiText-2 windows. Each layer contributes 20 groups at three bit
widths, so 60 candidates, and the second panel normalizes the adjacent-width difference
by the parameters that the extra bit adds, which is the marginal gain per added parameter
bit that the allocation ranks on (40 per layer). Both panels make the same comparison between
two scores, the local reconstruction error of the candidate and its response score:
panel~(A) correlates each of them with the measured divergence for the energy, as
Spearman $\rho$ and Kendall $\tau$, and panel~(B) does the same for the marginal gain,
as $\rho$ together with the overlap of the five highest-ranked candidates. The response score leads in all four rows. For the energy, $\rho$ is $0.975$--$0.990$ against
$0.637$--$0.895$ and $\tau$ is $0.867$--$0.924$ against $0.473$--$0.741$; for the marginal gain,
$\rho$ is $0.967$--$0.980$ against $0.476$--$0.881$ and the top-5 overlap reaches $1.0$ against $0.0$--$0.8$. Four layers in two models are audited, each at its reported
budget, so the rows are separate configurations and are not comparable with one
another; the advantage is also not uniform in every subset, since on Qwen3-4B layer 27
the top-10 overlap is $0.8$ for the response score against $0.9$ for the local error.
One group is perturbed at a time with the other weights in full precision, so this is a
local diagnostic rather than a joint-quantization result.

\begin{table}[!htbp]
\centering
\caption{Score against the whole-network output divergence, per sampled candidate.}
\label{tab:candidate_kl}
\small
\renewcommand{\arraystretch}{1.04}
\textbf{(A)} Response energy against the output divergence.
\par\addvspace{3pt}
\begin{tabular}{@{}llrrrr@{}}
\toprule
\multirow{2}{*}[-2.5pt]{Model} & \multirow{2}{*}[-2.5pt]{Layer} & \multicolumn{2}{c}{Spearman $\rho$} & \multicolumn{2}{c}{Kendall $\tau$} \\
\cmidrule(lr){3-4}\cmidrule(lr){5-6}
 & & Local error & Response score & Local error & Response score \\
\midrule
Qwen3-4B (2~bit) & 9 & 0.803 & \textbf{0.989} & 0.611 & \textbf{0.922} \\
 & 27 & 0.895 & \textbf{0.990} & 0.741 & \textbf{0.924} \\
Qwen3-8B (3~bit) & 8 & 0.637 & \textbf{0.976} & 0.473 & \textbf{0.867} \\
 & 24 & 0.848 & \textbf{0.975} & 0.678 & \textbf{0.881} \\
\bottomrule
\end{tabular}
\par\addvspace{8pt}
\textbf{(B)} Marginal gain per added parameter bit against the output divergence.
\par\addvspace{3pt}
\begin{tabular}{@{}llrrrr@{}}
\toprule
\multirow{2}{*}[-2.5pt]{Model} & \multirow{2}{*}[-2.5pt]{Layer} & \multicolumn{2}{c}{Spearman $\rho$} & \multicolumn{2}{c}{Top-5 overlap} \\
\cmidrule(lr){3-4}\cmidrule(lr){5-6}
 & & Local error & Response score & Local error & Response score \\
\midrule
Qwen3-4B (2~bit) & 9 & 0.514 & \textbf{0.967} & 0.6 & \textbf{1.0} \\
 & 27 & 0.714 & \textbf{0.980} & 0.8 & 0.8 \\
Qwen3-8B (3~bit) & 8 & 0.476 & \textbf{0.967} & 0.0 & \textbf{0.8} \\
 & 24 & 0.881 & \textbf{0.978} & 0.6 & \textbf{1.0} \\
\bottomrule
\end{tabular}
\par\vspace{3pt}
{\footnotesize\raggedright \textbf{Notes.} The candidate quantizer and the single-group protocol are those of
Table~\ref{tab:linearization_audit}, and the correlations of a row are pooled over the
candidates of one layer.\par}
\end{table}

\FloatBarrier

\FloatBarrier
\section{Implementation and Cost}
\label{app:implementation}

This appendix records the configuration behind the reported results and the
measured cost of the pipeline.

\paragraph{Configuration.}
DepthQuant uses group size 128, weight precisions {2, 3, 4} for the main comparison
and {1, 2, 3} at a requested average of 2 bit, GPTQ with block size 128, damping 0.01, asymmetric zero
points, sequential updates, and BF16 weights. The RTN and GPTQ baselines use uniform RTN and GPTQ at
the same group size, and the AMQ, SliM and SignRoundV2 rows are produced with the released
configuration of each method, AMQ with its native AWQ quantizer. Calibration uses 128 WikiText-2
training sequences of 2048 tokens, and the allocation stage prices its states against the
full-precision model on 96 additional WikiText-2 sequences of 512 tokens that do not overlap the
Stage-1 calibration samples. We evaluate zero-shot accuracy on
the six tasks of Section~\ref{sec:experiments} with the native tokenizer configuration of each model. Model checkpoints are the public releases of the families in Tables~\ref{tab:main_ppl} and~\ref{tab:main_results},
loaded through their native configuration files.

All zero-shot numbers use a single harness revision (\texttt{008fc2a2}), and every
baseline is run with its released configuration under the shared evaluation protocol.
Accuracy is the normalized accuracy for ARC-Challenge, ARC-Easy, HellaSwag, and
PIQA and the accuracy for WinoGrande and BoolQ, following the reporting convention
of SignRoundV2 \citep{cheng2025signroundv2}, with the six-task average taken as
their unweighted mean.

One-bit units follow the same affine rule as Eq.~\eqref{eq:minmax_scale_zero}, with
the fitted interval anchored at zero ($w_{\min}\le 0\le w_{\max}$) and the two codes
$\{0,1\}$: the grid then has two levels, one of which is zero, so a unit keeps a
single nonzero magnitude on the side that dominates its fitted range and maps the
remaining weights to zero, and a constant unit is stored as zeros.

\paragraph{Realized precision.}
Average bits are parameter-weighted counts of quantized weight bits. Within a
model and budget, the maps we allocate realize counts that agree to within
$0.001$~bit; AMQ is reported at its own native effective budgets and the two
labels are not interchangeable. Table~\ref{tab:realized_bits} lists the measured
values of representative configurations.

\begin{table}[!htbp]
\centering
\caption{Realized average bit of the reported configurations, to four decimal
places.}
\label{tab:realized_bits}
\small
\renewcommand{\arraystretch}{1.04}
\begin{tabular}{@{}llr@{}}
\toprule
Model & Requested & Realized average bit \\
\midrule
Llama-2-13B & 3 & 3.0001 \\
Qwen3-32B & 3 & 3.0003 \\
Qwen2.5-7B & 2.5 & 2.5007 \\
Gemma-2-9B & 2.5 & 2.5009 \\
 & 3 & 3.0008 \\
\bottomrule
\end{tabular}
\end{table}

\paragraph{Order of the range search.}
The per-row range refinement runs inside the GPTQ sequential pass. For each
group, the reconstruction reference is the group state at that point, which
already carries the compensation applied to earlier columns. For every output row
of the group we evaluate the multipliers that are admissible for its bit class on
the fixed grid, refit the scale and zero point from the candidate endpoints,
re-derive the integer codes, and keep the multiplier with the lowest local
reconstruction error. The selected endpoints then fix the row's grid, the
compensation for that group proceeds with the resulting quantized weights, and the
bit map is unchanged; rows outside the searched classes keep the plain asymmetric
fit. The allocation prices its states before this search is applied, so the priced
quantity is the sum of the isolated per-layer divergences rather than the joint
divergence of the final quantized model. This order is the one recorded by the reported runs: the range of each row is
decided from the weight state it receives, the codes follow from the refit
endpoints, and the error compensation that follows uses those quantized weights.

\paragraph{Measured cost.}
Table~\ref{tab:cost} lists the measured cost of the pipeline. The probe pass is a
one-time cost for a fixed model, candidate set, and calibration protocol; the
per-configuration figure covers quantization and evaluation on one GPU with the
probe scoring and the allocation reused, and the allocation solve covers the CPU
dynamic program only, excluding the GPU cost of computing the per-layer prices.
Changing the candidate set, for example from $\{2,3,4\}$ to $\{1,2,3\}$, requires
re-running the probe pass and the pricing, with no downstream result reused. The
audit of the short-depth score fixes the candidate quantizer of the scoring path,
whereas the pricing and the deployment use the GPTQ backend, so the transfer
between the two is measured end-to-end (Tables~\ref{tab:score_substitute}
and~\ref{tab:output_kl}) rather than by the audit. Packed-inference measurements are reported in Appendix~\ref{app:runtime_scale}.

\begin{table}[!htbp]
\centering
\caption{Measured cost of the reported pipeline.}
\label{tab:cost}
\small
\renewcommand{\arraystretch}{1.04}
\begin{tabular}{@{}ll@{}}
\toprule
Quantity & Measured value \\
\midrule
Budget states within the cap, per layer ($c=0.10$, 7B-class) & 5 \\
Reachable budget states, 3~bit ($c=0.10$, 32B-class) & 42{,}433 \\
Allocation solve, CPU (32B-class) & 4.07~s \\
Quantization throughput, 13B-class & $\approx$29~s per layer \\
Quantization throughput, 32B-class & $\approx$46~s per layer \\
Quantization and evaluation, 8B-class, allocation assets cached & 68--70~min on one GPU \\
Peak GPU memory, 8B-class & $\approx$7.6~GB \\
One-time probe pass, 8B-class, 128 samples & $\approx$10.4~h \\
\bottomrule
\end{tabular}
\end{table}

\FloatBarrier

\begingroup
\section{Runtime and Scaling}
\label{app:runtime_scale}

\paragraph{Overview.}\label{rev:ttzj_scale}
We also evaluate DepthQuant at a larger model scale.
On Llama-2-70B, it improves six-task accuracy over the strongest evaluated
baseline by 3.65 and 1.02 percentage points at 2 and 2.5~bit, respectively,
with lower perplexity on both datasets (Table~\ref{tab:runtime_70b_accuracy}).
We further measure the offline cost: Short-Depth Response Scoring and
Full-Depth Allocation's candidate evaluation dominate, taking 131.87 and
37.78 hours at 2~bit, respectively (Table~\ref{tab:runtime_70b_cost}).
To assess inference efficiency, we also benchmark the quantized model.
\phantomsection\label{rev:ttzj_deployment}
With a shared packed CUDA backend on Qwen2.5-7B, DepthQuant reaches 13.71 tokens/s
versus 12.06 for uniform 3-bit GPTQ, with nearly identical storage and peak memory
(Tables~\ref{tab:runtime_memory}--\ref{tab:runtime_latency}).

\paragraph{Offline cost and 70B results.}
Table~\ref{tab:runtime_70b_cost} reports the offline stages on an RTX A6000
server. Short-Depth Response Scoring uses shared probes over a fixed short
horizon. Full-Depth Allocation first evaluates each candidate's output KL,
then uses these values in a low-cost CPU dynamic-programming solve.
Scoring and candidate evaluation dominate the offline cost. The three stages in Table~\ref{tab:runtime_70b_cost} take about 170 hours in total per Llama-2-70B configuration: 171.15 hours at 2~bits and 170.67 hours at 2.5~bits.
The approximately 10.4-hour entry in Table~\ref{tab:cost} covers the complete
8B scoring pass over 128 calibration sequences.
Table~\ref{tab:runtime_70b_accuracy} reports perplexity and six-task accuracy
on Llama-2-70B and Qwen2.5-32B under the evaluation protocol of Section~\ref{sec:experiments}.
On Qwen2.5-32B at 2 bits, DepthQuant improves six-task accuracy over SliM by 4.89 percentage points, with lower perplexity on both datasets.

\begin{table}[!htbp]
\centering\small\color{black}
\captionsetup{font={color=black}}
\caption{\textbf{Offline computation on Llama-2-70B.} Times are in hours.}
\label{tab:runtime_70b_cost}
\renewcommand{\arraystretch}{1.04}
\begin{tabular}{@{}lrr@{}}
\toprule
Stage & 2 bit & 2.5 bit \\
\midrule
Short-Depth Response Scoring & 131.87 & 129.54 \\
Full-Depth Allocation: candidate evaluation & 37.78 & 39.49 \\
Final reconstruction with Per-Row Range Refinement & 1.50 & 1.64 \\
\bottomrule
\end{tabular}
\par\vspace{3pt}
{\footnotesize\raggedright\textbf{Notes.} Measurements use an RTX A6000 server;
scoring and final reconstruction each use one GPU, while candidate evaluation uses four.
Evaluation time is excluded.\par}
\end{table}

\begin{table}[!htbp]
\centering\small\color{black}
\captionsetup{font={color=black}}
\caption{\textbf{Larger-model quantization results.}}
\label{tab:runtime_70b_accuracy}
\renewcommand{\arraystretch}{1.04}
\begin{tabular}{@{}lclrrr@{}}
\toprule
Model & Avg. bit & Method & Wiki PPL $\downarrow$ & C4 PPL $\downarrow$ & ZS (\%) $\uparrow$ \\
\midrule
Llama-2-70B & 2 & RTN & 27.04 & 47.63 & 48.77 \\
 & & GPTQ & 6.88 & 11.77 & 56.30 \\
 & & SliM & 5.83 & 10.75 & 66.03 \\
\rowcolor{gray!8} & & DepthQuant & \textbf{5.16} & \textbf{8.63} & \textbf{69.68} \\
\midrule
 & 2.5 & SignRoundV2 & 4.75 & 7.05 & 74.89 \\
\rowcolor{gray!8} & & DepthQuant & \textbf{4.08} & \textbf{6.68} & \textbf{75.91} \\
\midrule
Qwen2.5-32B & 2 & RTN & 1{,}145.82 & 1{,}594.42 & 39.95 \\
 & & GPTQ & 13.87 & 32.23 & 51.18 \\
 & & SliM & 9.14 & 18.43 & 65.72 \\
\rowcolor{gray!8} & & DepthQuant & \textbf{8.11} & \textbf{15.52} & \textbf{70.61} \\
\bottomrule
\end{tabular}
\end{table}

\paragraph{Packed execution.}
DepthQuant assigns one bit width to each group of 128 consecutive input columns, shared by all output rows. Our custom CUDA kernel adapts SliM's
mixed-precision design~\citep{huang2024slimllm}, using group-aligned 64-column
tiles and precomputed packed offsets. The bit width is uniform within each tile.
During decoding, dequantization is fused with the matrix--vector product:
the kernel consumes packed codes, scales and zero points. Allocation and Per-Row Range
Refinement are performed offline.

We evaluate Qwen2.5-7B on one RTX 3090 with BF16 activations, batch size 1,
KV caching, and a shared PyTorch/custom-CUDA packed backend.
GPTQ uses uniform 3-bit weights; DepthQuant averages 3.0016 bits.
Throughput uses ten fixed prompts with 512 generated tokens each, including
prefill and decoding. Table~\ref{tab:runtime_memory} reports stored model size (WM)
and peak allocated GPU memory during generation (RM).
Prefill and decoding are also timed separately; Table~\ref{tab:runtime_latency}
reports the median of five runs after warm-up.

\begin{table}[!htbp]
\centering\small\color{black}
\captionsetup{font={color=black}}
\caption{\textbf{Packed inference on Qwen2.5-7B at an average of 3 bit.}}
\label{tab:runtime_memory}
\renewcommand{\arraystretch}{1.04}
\begin{tabular}{@{}lrrr@{}}
\toprule
Method & WM (GiB) & RM (GiB) & Token/s $\uparrow$ \\
\midrule
GPTQ & 4.528 & 5.374 & 12.06 \\
\rowcolor{gray!8} DepthQuant & 4.529 & 5.378 & \textbf{13.71} \\
\bottomrule
\end{tabular}
\end{table}

\begin{table}[!htbp]
\centering\small\color{black}
\captionsetup{font={color=black}}
\caption{\textbf{Prefill and decoding latency on Qwen2.5-7B.}}
\label{tab:runtime_latency}
\renewcommand{\arraystretch}{1.04}
\begin{tabular}{@{}clrr@{}}
\toprule
Input tokens & Method & Prefill (ms) $\downarrow$ & Decode (ms/token) $\downarrow$ \\
\midrule
128 & GPTQ & 306.04 & 79.74 \\
\rowcolor{gray!8} & DepthQuant & \textbf{291.50} & \textbf{70.31} \\
\midrule
512 & GPTQ & 1{,}053.76 & 81.17 \\
\rowcolor{gray!8} & DepthQuant & \textbf{1{,}037.42} & \textbf{71.70} \\
\bottomrule
\end{tabular}
\end{table}
\FloatBarrier
\paragraph{Extension to weight--activation quantization}
\label{rev:ttzj_activation}
The depth-propagation principle could also guide joint
weight--activation quantization. For a linear module, the joint output perturbation is
\begin{equation}
    \delta y=Q_W(W)Q_A(x)-Wx
    =\Delta W x+W\Delta x+\Delta W\Delta x,
    \label{eq:joint_wa_perturbation}
\end{equation}
where $\Delta W=Q_W(W)-W$ and $\Delta x=Q_A(x)-x$.
Short-Depth Response Scoring could propagate this joint perturbation, capturing
both error sources and their interaction, while Full-Depth Allocation could
evaluate candidates with activation quantization enabled throughout the model.
This provides a possible extension of the present weight-only formulation.

\FloatBarrier
\endgroup

\section{Scoring and Allocation Validation}
\label{app:validation}
\paragraph{Scoring horizon.}
We examine the information gained beyond local responses and the accuracy--cost trade-off of short- versus full-depth scoring.
We compare these scoring horizons on identical quantization candidates in Qwen3-8B.
Full-depth VJP measures the response at the last Transformer block's output.
We also evaluate final-model NLL-gradient scoring, using the mean absolute first-order change in next-token loss induced by each candidate perturbation. Direct output-KL scoring ranks the same bit upgrades by the reduction in model-output KL divergence on calibration text. Ranking accuracy is the fraction of equal-cost group pairs for which the predicted ordering of bit-upgrade benefits agrees with the measured reduction in held-out model-output KL. Each layer contains 64 sampled groups, with 675 pairs per upgrade.

\begin{table}[H]
\centering\small
\caption{Bit-upgrade ranking accuracy (\%) on Qwen3-8B.}
\label{tab:revision_ranking}
\begin{tabular}{@{}ccrrrrr@{}}\toprule
Layer & Upgrade & $d=1$ & $d=2$ & Full-depth VJP & NLL gradient & Output KL \\\midrule
8  & $2\to3$ &85.93&\textbf{89.93}&49.78&75.11&81.78\\
8  & $3\to4$ &77.48&\textbf{78.52}&57.19&70.52&67.26\\
24 & $2\to3$ &89.48&88.74&91.26&84.15&\textbf{95.26}\\
24 & $3\to4$ &89.93&90.67&91.85&76.44&\textbf{92.00}\\\bottomrule
\end{tabular}
\end{table}
\begin{table}[H]
\centering\small
\caption{Scoring cost on Qwen3-8B. Peak memory is allocated GPU memory.}
\label{tab:revision_scoring_cost}
\begin{tabular}{@{}lrrr@{}}\toprule
Scorer & Layer 8 (s) & Layer 24 (s) & Peak (GiB)\\\midrule
$d=1$ &174.07&256.94&2.21\\
\rowcolor{gray!8}$d=2$ &192.96&241.11&3.23\\
Full-depth VJP &5771.25&3306.29&16.69\\
Final-model NLL gradient &1432.22&728.13&16.69\\
Direct output KL &12421.91&6713.72&18.48\\\bottomrule
\end{tabular}
\end{table}
At layers 8 and 24, $d=2$ outperforms $d=1$ in three of four comparisons
and NLL-gradient scoring in all four. On held-out text, $d=2$ ranks both
types of bit upgrades more accurately than direct output-KL scoring at
layer 8, while direct output KL leads at layer 24
(Table~\ref{tab:revision_ranking}). Direct output-KL scoring takes
$64.4\times$ and $27.8\times$ as long as $d=2$ at layers 8 and 24,
respectively (Table~\ref{tab:revision_scoring_cost}). We use $d=2$ to rank
upgrades within layers and output KL to allocate bits across layers.

\paragraph{Full-depth response approximation.}
Observing the last Transformer block brings the measurement closer to the
model output but extends the path over which the first-order approximation must hold. At layer 8, the cosine similarity between predicted and measured
response projections drops from 0.852 at $d=2$ to 0.027 at full depth,
while relative projection error (error norm divided by
the measured projection norm) rises from 0.524 to 3.169.
At layer 24, the corresponding changes are smaller: 0.861 to 0.441 and
0.509 to 0.898. The larger mismatch at layer 8 helps explain the poorer
ranking of full-depth VJP there.

\paragraph{Joint quantization and budget resolution.}
We test whether allocation based on isolated-layer KL prices improves the jointly quantized model. We therefore evaluate the allocations before and after Full-Depth Allocation with all layers quantized simultaneously on Qwen3-4B at 2 bits. The before/after comparison fixes the parameter-bit budget and GPTQ reconstruction, without Per-Row Range Refinement. Pricing uses $96\times512$ tokens; the held-out $64\times2048$ tokens are used only for this diagnostic.
\begin{table}[H]
\centering\small
\caption{Joint-model divergence before and after Full-Depth Allocation.}
\label{tab:revision_joint}
\begin{tabular}{@{}lrrr@{}}\toprule
Allocation & Pricing KL & Held-out KL & Held-out NLL\\\midrule
Short-Depth Response Scoring &2.04330&1.89148&3.86442\\
\rowcolor{gray!8}+ Full-Depth Allocation &\textbf{1.93952}&\textbf{1.78339}&\textbf{3.75129}\\\bottomrule
\end{tabular}
\end{table}
\begin{table}[H]
\centering\small
\caption{Budget-window and resolution ablation on Qwen3-4B at 2 bits.}
\label{tab:revision_dense}
\begin{tabular}{@{}crrrrrr@{}}\toprule
$c$ & States & Step (bit) & Pricing (h) & Wiki & C4 & ZS (\%)\\\midrule
0.1 &5&0.05&2.75&21.72&\textbf{37.60}&51.18\\
0.5 &5&0.25&2.74&21.40&38.74&50.81\\
0.5 &11&0.10&5.36&21.40&38.26&\textbf{51.81}\\
0.5 &21&0.05&9.79&\textbf{21.09}&38.26&51.37\\\bottomrule
\end{tabular}
\end{table}
Full-Depth Allocation reduces joint KL by 5.08\% on pricing text and 5.71\% on held-out text, while also lowering held-out NLL. Widening the window and refining the step size yield mixed changes across the final metrics; within the wider window, pricing rises from 2.74 to 9.79 hours as the number of states increases from 5 to 21. The default window balances local budget resolution and pricing cost.
\FloatBarrier

\section{Robustness and Additional Comparisons}
\label{app:additional_comparisons}
\paragraph{Random-seed stability.}
To assess robustness to randomness, we repeat each complete native pipeline with seeds 1, 2, and 3 on Qwen3-4B at a requested average of 3 bits.
Method configurations and evaluation are fixed. Table~\ref{tab:revision_seeds} reports individual runs and the mean with sample standard deviation.
\begin{table}[H]
\centering\small
\caption{Full-pipeline seed variation on Qwen3-4B at 3 bits.}
\label{tab:revision_seeds}
\begin{tabular}{@{}clrrr@{}}\toprule
Seed & Method & Wiki PPL & C4 PPL & ZS (\%)\\\midrule
1 & SliM &15.19&22.45&65.97\\
 &SignRoundV2&19.68&26.43&64.36\\
\rowcolor{gray!8}&DepthQuant&14.73&21.61&67.84\\\midrule
2&SliM&15.36&22.42&65.99\\
 &SignRoundV2&19.53&26.33&65.78\\
\rowcolor{gray!8}&DepthQuant&14.51&21.72&67.64\\\midrule
3&SliM&14.96&22.36&66.38\\
 &SignRoundV2&19.69&26.92&65.50\\
\rowcolor{gray!8}&DepthQuant&14.58&21.78&67.67\\\midrule
Mean $\pm$ SD&SliM&$15.17\pm0.20$&$22.41\pm0.04$&$66.11\pm0.23$\\
 &SignRoundV2&$19.63\pm0.09$&$26.56\pm0.32$&$65.22\pm0.75$\\
\rowcolor{gray!8}&DepthQuant&$14.61\pm0.11$&$21.70\pm0.09$&$67.72\pm0.11$\\\bottomrule
\end{tabular}
\end{table}
DepthQuant has the lowest perplexity on both datasets and the highest six-task accuracy in every run.

\paragraph{Allocation and reconstruction.}
DepthQuant applies Per-Row Range Refinement during quantization after bit allocation.
Table~\ref{tab:modules_avg3} measures the incremental effects of Full-Depth Allocation and range refinement starting from a propagation-aware allocation. To examine allocation and reconstruction separately, we first freeze maps from each native method and reconstruct from the original full-precision weights using a shared backend (Table~\ref{tab:revision_backends}). Group size is 128 and calibration uses $128\times2048$ tokens. Maps retain their main-table budgets.
\begin{table}[!htbp]
\centering\small
\caption{Frozen allocations under shared backends on Qwen3-8B at nominal 3 bits.}
\label{tab:revision_backends}
\begin{tabular}{@{}llrrr@{}}\toprule
Backend & Allocation & Wiki PPL & C4 PPL & ZS (\%)\\\midrule
GPTQ&SliM&11.17&17.88&68.12\\
&AMQ&11.11&17.89&67.98\\
&SignRoundV2&14.11&21.97&67.30\\
\rowcolor{gray!8}&DepthQuant&\textbf{10.79}&\textbf{17.23}&\textbf{69.99}\\\midrule
\shortstack[l]{GPTQ + Per-Row\\Range Refinement}&SliM&11.37&18.28&70.63\\
&AMQ&10.78&17.54&69.92\\
&SignRoundV2&12.08&19.60&69.05\\
\rowcolor{gray!8}&DepthQuant&\textbf{10.64}&\textbf{17.09}&\textbf{71.95}\\\midrule
AWQ&SliM&\textbf{11.09}&17.62&70.69\\
&AMQ&11.43&17.82&70.39\\
&SignRoundV2&13.37&21.00&69.67\\
\rowcolor{gray!8}&DepthQuant&11.16&\textbf{17.55}&\textbf{71.48}\\\bottomrule
\end{tabular}
\end{table}
\FloatBarrier
DepthQuant retains the highest six-task accuracy across these backends, exceeding the strongest competing allocation by 1.87, 1.32, and 0.79 percentage points under GPTQ, GPTQ with refinement, and AWQ, respectively. Range refinement improves six-task accuracy for all three competing allocations. Under AWQ, DepthQuant also has the lowest C4 perplexity, with WikiText-2 perplexity within 0.6\% of SliM.
\par Next, we fix the DepthQuant map and compare AWQ, OmniQuant, and GPTQ with Per-Row Range Refinement on two models (Table~\ref{tab:revision_fixedmap}).
\begin{table}[!htbp]
\centering\small
\caption{Reconstruction with the DepthQuant map fixed at 3 bits.}
\label{tab:revision_fixedmap}
\begin{tabular}{@{}llrrr@{}}\toprule
Model & Reconstruction & Wiki PPL & C4 PPL & ZS (\%)\\\midrule
Qwen3-8B &AWQ&11.16&17.55&71.48\\
&OmniQuant&11.48&18.02&69.58\\
\rowcolor{gray!8}&\shortstack[l]{GPTQ + Per-Row\\Range Refinement}&\textbf{10.64}&\textbf{17.09}&\textbf{71.95}\\\midrule
Qwen2.5-7B &AWQ&7.93&13.43&71.89\\
&OmniQuant&7.67&13.39&72.61\\
\rowcolor{gray!8}&\shortstack[l]{GPTQ + Per-Row\\Range Refinement}&\textbf{7.45}&\textbf{13.10}&\textbf{72.98}\\\bottomrule
\end{tabular}
\end{table}
\FloatBarrier
\begin{samepage}
AWQ uses activation scaling and activation-weighted clipping before rounding. OmniQuant uses learnable weight clipping. Per-Row Range Refinement selects discrete row-wise range factors by weight reconstruction within the GPTQ compensation process. With the bit map fixed, GPTQ with Per-Row Range Refinement achieves lower perplexity on both datasets and higher six-task accuracy than AWQ and OmniQuant on both models.
\par\end{samepage}

\paragraph{Additional native baselines.}
We evaluate uniform W2A16 SignRoundV2 and native 3-bit SFMP under the shared perplexity and six-task protocol.
SFMP's nominal budget counts target-weight bits; its storage cost including metadata is approximately 3.25 bits per weight.
Uniform W2A16 SignRoundV2 attains lower C4 perplexity and higher six-task accuracy, whereas DepthQuant attains lower WikiText-2 perplexity (Table~\ref{tab:revision_baselines}).
The pipelines differ in both reconstruction and allocation. SignRoundV2 learns rounding and quantization ranges through block reconstruction, while DepthQuant combines propagation-aware allocation with GPTQ and Per-Row Range Refinement. Its average-2-bit maps also contain more aggressively compressed 1-bit groups. These differences may contribute to the observed performance gap. Mixed-precision comparisons are given in Tables~\ref{tab:main_ppl} and~\ref{tab:main_results}, while Table~\ref{tab:revision_backends} compares allocations under shared reconstruction backends. Learned reconstruction could complement propagation-aware allocation.
\begin{table}[H]
\centering\small
\caption{Additional native-baseline comparisons.}
\label{tab:revision_baselines}
\begin{tabular}{@{}cllrrr@{}}\toprule
Bit &Model&Method&Wiki PPL&C4 PPL&ZS (\%)\\\midrule
2&Qwen3-8B&SignRoundV2&24.88&\textbf{27.54}&\textbf{61.45}\\
\rowcolor{gray!8}&&DepthQuant&\textbf{18.67}&40.39&57.12\\
2&Qwen2.5-7B&SignRoundV2&14.04&\textbf{19.97}&\textbf{63.38}\\
\rowcolor{gray!8}&&DepthQuant&\textbf{12.69}&31.83&57.75\\\midrule
3&Qwen3-4B&SFMP&16.46&23.03&\textbf{67.79}\\
\rowcolor{gray!8}&&DepthQuant&\textbf{14.50}&\textbf{21.54}&67.37\\
3&Qwen2.5-7B&SFMP&7.79&\textbf{13.02}&72.08\\
\rowcolor{gray!8}&&DepthQuant&\textbf{7.45}&13.10&\textbf{72.98}\\\bottomrule
\end{tabular}
\end{table}
At 3 bits, DepthQuant reduces WikiText-2 and C4 perplexity relative to SFMP by 11.91\% and 6.47\% on Qwen3-4B. On Qwen2.5-7B, it lowers WikiText-2 perplexity and improves six-task accuracy by 0.90 percentage points.

\paragraph{Knowledge-intensive evaluation.}
We evaluate zero-shot MMLU across all 57 subjects and 14,042 questions.
Accuracy is aggregated over questions, with native reconstruction for each method at nominal 3 bits; AMQ and SFMP use approximately 3.25 bits including metadata.
\begin{table}[H]
\centering\small
\caption{Zero-shot MMLU accuracy (\%) at nominal 3 bits.}
\label{tab:revision_mmlu}
\begin{tabular}{@{}lrr@{}}\toprule
Method&Qwen3-4B&Qwen2.5-7B\\\midrule
FP reference (16 bits)&68.34&71.88\\
RTN&52.02&65.15\\
GPTQ&56.62&65.24\\
SliM&60.38&65.13\\
AMQ&60.15&67.48\\
SignRoundV2&\textbf{63.86}&67.74\\
SFMP&63.43&67.37\\
\rowcolor{gray!8}DepthQuant&63.43&\textbf{68.42}\\\bottomrule
\end{tabular}
\end{table}
DepthQuant ranks first among the quantized models on Qwen2.5-7B and ties SFMP for second on Qwen3-4B.
\FloatBarrier

\end{document}